\documentclass[manuscript,nonacm]{acmart}
\newif\ifsubmit
\submitfalse	% Default to 'draft' mode
\usepackage[ruled]{algorithm2e} % For algorithms
\usepackage{amsmath}
\usepackage{array}
\usepackage{bm}
\usepackage{booktabs} % For formal tables
\usepackage{enumitem} % to fiddle with enumerate spacing
\usepackage{framed}
\usepackage{graphicx}
\usepackage{makecell}
\usepackage{microtype}
\usepackage{multicol,multirow}
\usepackage{pbox}
\usepackage{siunitx}
\usepackage{soul}
\usepackage{tikz}
\usepackage{rotating}
\usepackage{float} 
\usepackage{longtable}
\usepackage{booktabs}
\usepackage{array}
\usepackage{tfrupee}
\usepackage{tabularx}
\usepackage{booktabs}
\usepackage{array}
\usepackage{mdframed}

\usepackage{epigraph}
\usepackage{etoolbox}
\makeatletter
\patchcmd{\epigraph}{\@epitext{#1}}{\itshape\@epitext{#1}}{}{}
\makeatother

\usepackage{standalone}
\usepackage{subcaption} 
\usepackage{tabularx}
\usepackage{tabulary}
\usepackage{tikz}
\usepackage{url} 

\usepackage{booktabs}
\usepackage{longtable}
\usepackage{array}
\usepackage{ragged2e} % For better text alignment in columns
\usepackage{balance}       % to better equalize the last page
\usepackage{color}
\usepackage{booktabs}
\usepackage{textcomp}
\usepackage{ccicons}          % Cite your images correctly!
\newlength{\thinline}
\newlength{\thickline}
\newlength{\smrowspace}
\newlength{\medrowspace}
\newcommand{\sysname}{ISL-Connect\xspace}
\newcommand{\popsign}{PopSign ASL v1.0\xspace}

\usepackage{caption}
\usepackage[nolist]{acronym}

\ifsubmit
    \newcommand{\hey}[1]{\relax}
    \newcommand{\sou}[1]{\relax}
    \newcommand{\tim}[1]{\relax}
    \newcommand{\sj}[1]{\relax}
    \newcommand{\yb}[1]{\relax}
    \newcommand{\sg}[1]{\relax}
    \newcommand{\sd}[1]{\relax}
\else
    \newcommand{\hey}[1]{\textcolor{red}{{[{#1}]}}}
    \newcommand{\sou}[1]{\textcolor{blue}{{[{#1--Sougata}]}}}

    \newcommand{\yb}[1]{\textcolor{orange}{{[{#1--Yash}]}}}
    \newcommand{\sg}[1]{\textcolor{yellow}{{[{#1--Surjya}]}}}
    \newcommand{\sd}[1]{\textcolor{brown}{{[{#1--Sravan}]}}}
    \newcommand{\changes}[1]{\textcolor{black}{#1}}
    
\fi
\newcommand{\noind}[0]{\vspace{5 pt} \noindent}
\newcommand{\noindpar}[1]{\noind {\bf #1}}
\newcommand\MyBox[2]{
  \fbox{\lower0.75cm
    \vbox to 1.7cm{\vfil
      \hbox to 1.7cm{\hfil\parbox{1.4cm}{#1\\#2}\hfil}
      \vfil}%
  }%
}

\begin{acronym}
\acro{LOSO}{leave-one-signer-out}
\acro{ISLRTC}{Indian Sign Language Research and Training Centre}
\acro{ISL}{Indian Sign Language}
\acro{ASL}{American Sign Language}
\acro{BSL}{British Sign Language}
\acro{CSL}{Chinese Sign Language}
\acro{CGM}{Continuous Glucose Monitor}
\acro{IRB}{Institutional Review Board}
\acro{BLE}{Bluetooth Low Energy}
\acro{PCB}{printed circuit board}
\acro{RTC}{real-time clock}
\acro{ERM}{Eccentric Rotating Mass}
\acro{CSI}{Channel State Information}
\acro{HAR}{human activity recognition}
\acro{SAFER}{Single Antenna device-based Fine-grained Eating Recognition}
\acro{SAHAR}{Single Antenna device-based Human Activity Recognition}
\acro{EMG}{electromyogram }
\acro{IoT}{Internet of Things}
\acro{IMU}{Inertial Measurement Unit}
\acro{OFDM}{Orthogonal Frequency Division Multiplexing}
\acro{CNN}{convolutional neural network}
\acro{RNN}{Recurrent Neural Network}
\acro{USRP}{Universal Software Radio Peripheral}
\acro{MIMO}{Multiple Input, Multiple Output}
\acro{TPR}{true positive rate}
\acro{FPR}{false positive rate}
\acro{SandDune}{ Single ANtenna Device for Detecting User’s Natural Eating habits}
\acro{WiFiAP}{Wi-Fi Access Point}
\acro{WiFiSTA}{Wi-Fi Station Device}
\acro{SMOTE}{Synthetic Minority Over-sampling Technique}
\acro{H2M}{Hand-to-Mouth}
\acro{CDI}{ Communicative Development Inventories}
\acro{I3D}{Inflated 3D ConvNet}
\end{acronym}

\usepackage{algorithmic}
\usepackage{graphicx}
\usepackage{textcomp}
\usepackage{xcolor}
\def\BibTeX{{\rm B\kern-.05em{\sc i\kern-.025em b}\kern-.08em
    T\kern-.1667em\lower.7ex\hbox{E}\kern-.125emX}}

\newcommand{\openquote}{%
  \makebox[0pt][r]{\raisebox{-0.3ex}{\scalebox{4}{\color{gray}``}}\kern0.1em}
}
\newcommand{\closequote}{%
  \makebox[0pt][l]{\kern0.1em\raisebox{-1.2ex}{\scalebox{4}{\color{gray}''}}}
}

\definecolor{quotegray}{RGB}{220, 220, 220}

\AtBeginDocument{%
  \providecommand\BibTeX{{%
    Bib\TeX}}}

\makeatletter
\renewcommand\@acmSubmissionID{}
\makeatother

\begin{document}

\title{ISL-Connect: A Large-Scale Real-World Indian Sign Language Dataset Collected from \changes{Deaf} Signers}

\author{Sudhamsu Mouli}
\authornote{Both authors contributed equally to this research.}
\email{2024pdf018@goa.bits-pilani.ac.in}
\author{Nithin Raj K}
\authornotemark[1]
\email{p20250420@goa.bits-pilani.ac.in}
\affiliation{%
  \institution{BITS Pilani K.K. Birla Goa campus}
  \state{Goa}
  \country{India}
}

\author{Ananay Gupta}
\email{agupta799@gatech.edu}
\author{Tejal Dahake}
\email{tdahake3@gatech.edu}
\affiliation{%
  \institution{Georgia Institute of Technology}
  \city{Atlanta, Georgia}
  \country{United States}
}

\author{Anushka Pandit}
\email{f20220674@goa.bits-pilani.ac.in}
\author{Riya Gandhi}
\email{f20230045@goa.bits-pilani.ac.in}
\affiliation{%
  \institution{BITS Pilani K.K. Birla Goa campus}
  \state{Goa}
  \country{India}
}

\author{Sahir Shahryar}
\email{sahirshahryar@gmail.com}
\affiliation{%
  \institution{Georgia Institute of Technology}
  \city{Atlanta, Georgia}
  \country{United States}
}

\author{Anuja Pinge}
\email{p20200052@goa.bits-pilani.ac.in}
\affiliation{%
  \institution{BITS Pilani K.K. Birla Goa campus}
  \state{Goa}
  \country{India}
}

\author{Muskan Shaikh}
\affiliation{%
  \institution{AYJNISHD, CRC}
  \state{Goa}
  \country{India}}

\author{William C. Neubauer}
\email{wneubauer4@gatech.edu}
\author{Celeste Mason}
\email{celeste.m@gatech.edu}
\affiliation{%
  \institution{Georgia Institute of Technology}
  \city{Atlanta, Georgia}
  \country{United States}
}

\author{Ken Takaki}
\email{takaki@akg.t.u-tokyo.ac.jp}
\affiliation{
\institution{The University of Tokyo}
\city{Tokyo}
\country{Japan}
}

\author{Swaroop Joshi}
\email{swaroopj@goa.bits-pilani.ac.in}
\author{Sravan Danda}
\email{dandas@goa.bits-pilani.ac.in}
\affiliation{%
  \institution{BITS Pilani K.K. Birla Goa campus}
  \country{India}
}

\author{Surjya Ghosh}
\email{surjyag@goa.bits-pilani.ac.in}
\affiliation{%
  \institution{BITS Pilani K.K. Birla Goa campus}
  \state{Goa}
  \country{India}
}

\author{Thad Starner}
\email{thad.starner@cc.gatech.edu}
\affiliation{%
  \institution{Georgia Institute of Technology}
  \city{Atlanta, Georgia}
  \country{United States}
}

\author{Sougata Sen}
\email{sougatas@goa.bits-pilani.ac.in}
\affiliation{%
  \institution{BITS Pilani K.K. Birla Goa campus}
  \country{India}
}

\renewcommand{\shortauthors}{Mouli et al.}

\newcommand{\notesg}[1]{\textcolor{red}{{(<--SG: #1)}}}

%%%%%%%%%%%%%%%%%%%%%%%%%%%%
% native = deaf person born to deaf parents. Did you mean this?  
% deaf = medical condition; 
% Deaf = someone who communicates in sign.  
% I suggest 15 Deaf signers or 15 deaf signers depending on your meaning
%%%%%%%%%%%%%%%%%%%%%%%%%%%%%%%%%%%%%%%%%%%%%%%%%%%%%%%%%5
 

\begin{abstract}
\changes{
Large-scale video datasets that capture real-world variability across users and environments are essential for building robust sign language recognition systems, particularly for mobile applications used on the move.  
However, large-scale datasets for Indian Sign Language~(ISL) remain limited, especially in free-living conditions. 
To address this gap, we introduce \emph{\sysname}, a large-scale video dataset of isolated ISL words collected from 15 Deaf signers using commodity tablets in unconstrained environments. 
It comprises over 86,000 videos spanning 500 concepts (approximately 174 repetitions per concept), capturing variability in backgrounds, lighting conditions, and signing styles. 
%We describe the dataset design, collection protocol, and annotation process, and analyze the dataset's characteristics. 
We benchmark three recognition pipelines, \popsign, MASA and an I3D-based model, under signer-dependent and leave-one-signer-out settings across 489 classes, obtained by merging synonyms and homonyms within the 500-concept vocabulary. 
Under leave-one-signer-out evaluation, they reach Top-1 accuracies of 90.53\%, 86.63\%, and 88.02\%, respectively.
%We further analyze the effects of vocabulary size and reduced input frame rate on recognition performance. 
We also analyze signer count, vocabulary size, frame rate, error sources, and transfer to other ISL datasets.
Trained on \sysname, a model achieves 62.89\% and 72.87\% Top-1 accuracy on INCLUDE and FDMSE-ISL datasets for signs with matching forms across datasets. 
\sysname provides a sign language recognition benchmark for ubiquitous computing and accessibility applications and is released under a CC-BY 4.0 license.}

\end{abstract}





% % \input{ResponseToReviewers}

% % \clearpage
% \setcounter{page}{1}

\maketitle

\begin{figure}
    \centering
    \includegraphics[width=0.66\textwidth]{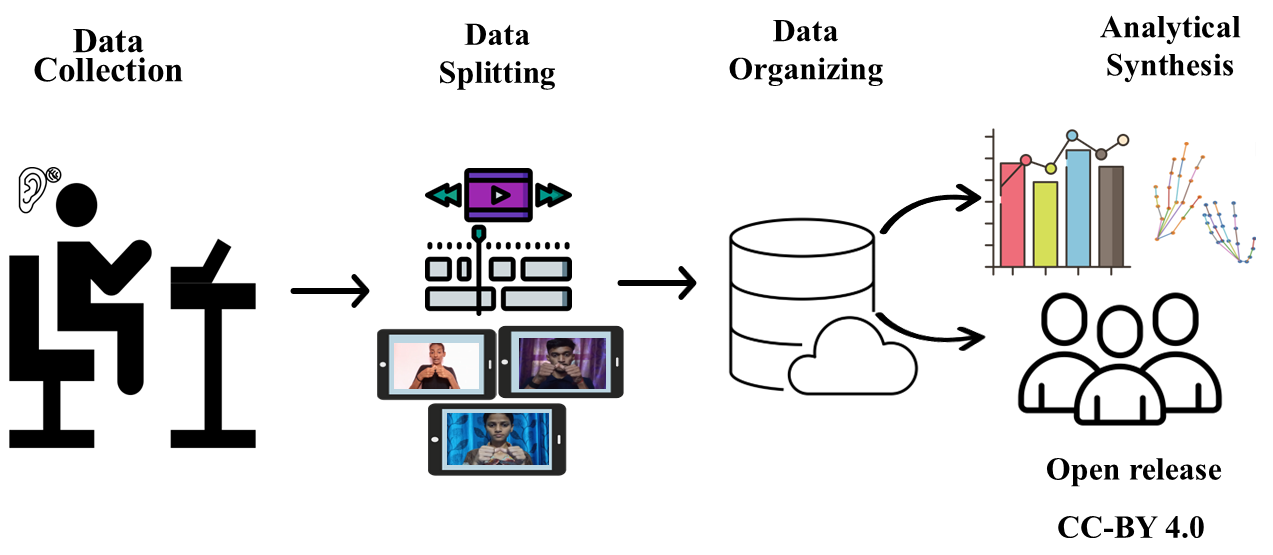}
    \captionof{figure}{Overview of the \sysname pipeline. The dataset is collected from Deaf signers using tablet-based capture in real-world environments, followed by data splitting, organizing and analysis. The resulting dataset supports benchmarking and deployment of mobile sign language recognition systems in ubiquitous, everyday settings. 
    %This end-to-end design prioritizes ecological validity at collection and real-world deployability at inference. 
 \vspace{0.2in}%\hey{Visual immersion is incorrect in our case. These people are expert signers. Additionally, there should be screen where a phone screen is shown. Users are playing a game like boggle and the phone is allowing detecting it in real time. Text is not needed in the picture. It can go in the caption. Always capitalize the first alphabet of a word after a period. }
    }
    \label{fig:introPic}
\end{figure}

\section{Introduction}\label{sec:intro}
%Title - Must include the keyword “dataset” in the title to clearly state that it is a dataset paper, such as “The OnHW Dataset: Online Handwriting Recognition from IMU-Enhanced Ballpoint Pens with Machine Learning”, or “VREED: Virtual Reality Emotion Recognition Dataset Using Eye Tracking \& Physiological Measures”. 

%\hey{Rationale for a new dataset - The authors should justify the motivation for a new dataset and its setting and embed this explanation in the introduction and possibly detail it in the related work section. Typically this part would highlight what is currently lacking among existing state-of-the-art datasets, and/or the novel aspects of the presented dataset. The authors would argue for the benefits of the proposed dataset, highlighting the new type of research which it enables, or the new questions it can help address when released (regardless of whether this is part of the authors’ own research agenda or broader research avenues which could be explored by the wider community).}

According to the Directorate General of Health Services of the Ministry of Health and Family Welfare, Government of India, approximately 63 million people suffered from significant hearing impairment%, i.e., 6.3\% of the Indian population
~\cite{DGHS_NPPCD}. 
%This total is approximately 15\% of the deaf population of the world, where world deafness is at 430 million
This represents approximately 15\% of the global population of people with significant hearing impairment, estimated at 430 million~\cite{who_deaf}.   
\changes{For many Deaf individuals, sign language serves as the primary means of communication, making automatic sign language recognition an important enabling technology for accessible human-computer interaction. 
Recent advances in ubiquitous computing, computer vision, and deep learning have led to substantial progress in sign language recognition, bringing such technologies closer to practical deployment. % in applications such as communication support, and accessibility services. %, and interactive learning. 
However, the success of these systems depends on the availability of large-scale datasets that capture the diversity of signing in everyday settings, and such datasets remain scarce, particularly for Indian Sign Language (ISL). 
% However, the success of these systems depends fundamentally on the availability of large-scale datasets that capture the diversity of signing encountered in everyday settings. 
% While recognition algorithms have advanced rapidly, large datasets collected under realistic conditions remain scarce, particularly for Indian Sign Language~(ISL), limiting the development and evaluation of robust sign language recognition systems that can perform reliably outside the lab setting. 
}

\changes{
In a 2025 national survey in India, 85.5\% of households had at least one smartphone, and 97.1\% of persons aged 15 to 29 had used a mobile phone in the previous three months~\cite{phoneusestat2025}. 
In comparison, fewer than 10\% of Indian households own either a computer or a laptop~\cite{laptop2025}.
A recognition system that most people can use must therefore work with the camera on a mobile device in everyday settings, under varying background, lighting, and camera-angle conditions encountered in everyday use.  
This constraint has consequences for both the data and the capture device. 
In terms of data, building such systems requires large-scale datasets collected under free-living conditions, not just controlled studio capture. 
\popsign is one such example.  
It used smartphone videos of isolated words signed by Deaf signers to train the recognition model used by a real-time game~\cite{popsign, popsignWebsite}. 
%This illustrates a broader point -- building recognition systems for mobile and ubiquitous deployment requires large-scale datasets collected under free-living conditions, not just controlled studio capture. 
It is one of several large-scale \ac{ASL} efforts~\cite{desai2023asl,Li2020WLASL}, but, to our knowledge, \ac{ISL} has no comparable dataset collected on mobile devices in free-living conditions. 
In terms of the capture device, it must leave both hands free because \ac{ISL} frequently uses both hands.
A handheld phone is therefore impractical without a stand. Even so, the screen size on most smartphones is not sufficient for both the data collection interface and for showing the signer their own video for reference.
Accordingly, we chose to collect data using a tablet, a commodity mobile device,  mounted on a stand, which leaves both hands free and provides enough room for the collection interface~(Section~\ref{subsec:designdecisions}). 
% Building accurate and robust sign language recognition systems that work in practice increasingly requires operating on mobile and ubiquitous devices, where users can interact with such systems in everyday settings rather than being confined to a lab or studio. 
% This shift changes the data requirements for training such systems. 
% Models must learn to handle variability in background, lighting, camera angle, and signer behavior that comes from capturing data on commodity devices in uncontrolled environments, not the constrained conditions of studio recording. 
% Mobile sign language recognition systems, such as  \popsign for \ac{ASL}, demonstrates what becomes possible when models are trained on data collected under such conditions.~\cite{popsignWebsite}. 
% \popsign used video of isolated words signed by Deaf signers, captured via smartphones in everyday settings, to train a recognition model used in a real-time, gamified application. 
% This illustrates a broader point -- building recognition systems for mobile and ubiquitous deployment requires large-scale datasets collected under free-living conditions, not just controlled studio capture. 
% While recent efforts have begun collecting such datasets for \ac{ASL}~\cite{popsign,desai2023asl,Li2020WLASL}, comparable resources for \ac{ISL} remain limited, particularly under real-world conditions. 
% This lack of large-scale, free-living ISL datasets is a critical barrier to developing and deploying practical sign language recognition systems for real-world, mobile use.
}

% Existing video-based sign language datasets face several key limitations that hinder their applicability for real-world deployment. 
% In particular, they (1)~often lack data collected in free-living environments, (2)~rely on non-representative capture setups, (3)~provide insufficient repetitions per word for robust model training, and (4)~depend on hearing or semi-trained signers.  
% Together, these challenges limit the ability of current systems to generalize across users and perform reliably in practical, everyday scenarios. 
% We next discuss the impact of each of these limitations. 

\changes{Existing sign language datasets fall short of what such recognition systems need in three ways.  
    First, they rely on data collected in studio or lab conditions, with constrained backgrounds and fixed, professional camera setups, rather than free-living environments using commodity devices. %, such as smartphones and tablets, that a deployed system would actually be used in. 
    %often lack data collected in free-living environments, relying instead on studio or lab conditions. 
    %Second, they rely on non-representative capture setups, using fixed cameras or professional equipment rather than the commodity devices people actually use. 
    Second, they provide too few repetitions per word, limiting how well models can learn to generalize. 
    Third, they often rely on hearing or semi-trained signers rather than Deaf signers, potentially affecting how well the data reflects the signing practices of Deaf communities.  
Together, these limitations restrict how well current systems generalize across users and perform reliably in everyday scenarios. 
We discuss each of these limitations in turn.}

A key limitation of existing \ac{ISL} datasets is \changes{that their capture conditions do not match mobile, free-living use. }
%Many existing datasets are recorded in studios with constrained backgrounds, fixed camera setups, and high-quality recording equipment\changes{, which do not reflect how sign language recognition systems are increasingly expected to operate, on mobile and ubiquitous devices, in unconstrained everyday environments. }
Imagine playing a sign language recognition game using your smartphone's selfie camera against a noisy background, where a model trained on laboratory data is used to determine gestures; past ubiquitous computing research has demonstrated that models trained on laboratory data perform poorly in free-living conditions~\cite{Potter2025PAAWSDataset}. 
While studio or lab setups enable clean data collection, they reduce the variability \changes{needed to build models that generalize to real-world, mobile use. } %in the resulting models for tackling real-world scenarios. 
\changes{Datasets collected in everyday environments using portable devices remain scarce, which makes it difficult to study how models perform under realistic variations. % in background, lighting, and capture quality. 
}

A \changes{second} limitation is the small number of repetitions per word in existing datasets. 
%Many ISL datasets provide only a limited number of samples per class. 
For \ac{ISL} specifically, the INCLUDE dataset provides an average of about 17 repetitions per word~\cite{include}, while the {FDMSE-ISL} dataset has 20 repetitions per word~\cite{patra2024hierarchical}. 
% Furthermore, even in controlled settings, the existing \ac{ISL} datasets lack the scale to train robust models. 
% Indeed, as discussed in Section~\ref{sec:related}, existing \ac{ISL} datasets collected in controlled setting typically provide fewer than 30 repetitions per word, limiting their effectiveness for training robust models. 
\changes{Even in controlled settings, existing ISL datasets typically provide fewer than 30 repetitions per word, which limits their effectiveness for training robust models. } 
We could not find an \ac{ISL} dataset with more than 5 repetitions per word collected in a free-living setting. 
The limited number of samples per class, combined with controlled recording conditions, often leads to models that fail to learn robust and generalizable representations. 
%Such models perform well in laboratory settings but degrade significantly in real-world use.

%Finally, several existing datasets rely on semi-trained signers. 
\changes{A third limitation is that several existing datasets rely on semi-trained or hearing signers rather than Deaf signers. }
RWTH-PHOENIX-Weather~\cite{camgoz2018neural}, for example, was not collected from Deaf signers. %; \changes{hearing individuals may not exhibit natural signing patterns. }%, and instead rely on hearing individuals who may not exhibit natural signing patterns. 
Since sign languages are central to the Deaf communities, %involving Deaf signers is essential to ensure that the collected data reflects authentic signing practices and aligns with the needs  of the community such systems are intended to serve
datasets collected from Deaf signers can better reflect the signing practices of the community these systems are intended to serve~\cite{bragg2019sign, mukushev2022fluentsigners}. 
To address these gaps, we introduce \sysname, a large-scale dataset of isolated \ac{ISL} words collected from 15 Deaf signers using commodity tablets in unconstrained environments. 
First, the use of portable tablets for data collection in free-living settings allows the dataset to capture realistic variations in backgrounds and lighting conditions that are representative of real-world conditions. 
%Data collected through such commodity devices more closely reflects how sign language input is captured in practical applications, making it better suited for developing and evaluating deployable systems. 
Second, the approximately 174 repetitions per concept enable researchers to study how a sign varies across signers and conditions. 
Third, by involving Deaf signers, \sysname ensures that the recorded data reflects authentic signing practices and real-world usage contexts. 
%Finally, by providing a substantial number of repetitions per word across multiple signers, the dataset enables more effective model training and systematic study of generalization and robustness. 
\changes{
%These properties support research on user-independent recognition, robustness to real-world variability, the effect of data scale, and performance under deployment constraints such as reduced frame rates. 
We note, however, that while \sysname may be a relatively large and valuable dataset, it is not a broadly representative sample of \ac{ISL} signing across India's regional and dialectal variation. 
Free-living capture addresses the realism of the environments and behaviors, but does not by itself provide coverage of the full diversity of \ac{ISL} usage across regions, dialects, ages, and signing styles. 
We discuss this distinction further in Section~\ref{subsec:limitation}. 
Figure~\ref{fig:introPic} provides an overview of the \sysname pipeline. } 
Overall, the main contributions of this paper are: 

\begin{itemize}
    \item \changes{\textbf{Dataset contribution: } We introduce \sysname, one of the largest isolated-sign datasets for \ac{ISL}. 
    It comprises 86,978 %\nithin{86906 after removing corrupted videos } 
    videos spanning 500 concepts, collected from 15 Deaf ISL signers using tablets in unconstrained environments. 
    After removing 72 unusable videos, the release has 86,906 videos totaling over 111 hours, with an average of approximately 174 repetitions per concept.
    %The dataset totals over 111 hours of video, with an average of approx 174 repetitions per concept. 
    We merge synonyms and homonyms into 489 classes, and the release provides labels for both the 500 concepts and the 489 classes. 
    We release \sysname, including raw videos and landmarks extracted using MediaPipe and MMPose, and standardized train/test splits, under a CC-BY 4.0 license to support future \ac{ISL} applications.}

    \item \changes{\textbf{Methodological contribution: } We design and deploy a tablet-based capture pipeline with guided prompting, session-based recording, automated segmentation using interaction metadata, and multi-stage annotation with quality control.
    The pipeline enables scalable data collection in free-living settings. 
    We describe the study design and data collection process in depth to support replication.}

    \item \changes{\textbf{Empirical contribution: } We benchmark three recognition pipelines on \sysname: \popsign~\cite{popsign} and MASA~\cite{zhao2024masa}, which use MediaPipe and MMPose landmarks respectively, and I3D~\cite{carreira2017quo}, which operates on raw RGB video, following the evaluation protocol used in WLASL~\cite{Li2020WLASL}.
    We evaluate them under leave-one-signer-out (LOSO) and signer-dependent cross-validation across 489 classes. %, obtained by merging synonyms and near-homonyms within the 500-concept vocabulary.
    \popsign reaches 90.53\%, I3D 88.02\%, and MASA 86.63\% Top-1 LOSO accuracy.
    We also analyze the effects of training data, number of training signers, vocabulary size, and frame rate (a constraint of on-device use), the sources of recognition errors, and transfer to two existing ISL datasets. 
    % We benchmark two landmark-based sign language recognition pipelines, \popsign~\cite{popsign} and MASA~\cite{zhao2024masa}, using MediaPipe~\cite{lugaresi2019mediapipe} and MMPose~\cite{mmpose2020} landmarks under \ac{LOSO} and person-dependent settings across 489 classes, obtained by merging synonyms and near-homonyms within the 500-concept vocabulary. PopSign achieves 90.53\% and MASA 86.63\% Top-1 LOSO accuracy. To complement these landmark-based results, we additionally evaluate an I3D-based baseline~\cite{piergiaj-i3d}, operating directly on raw RGB video, following the RGB baseline convention established by WLASL~\cite{Li2020WLASL}, providing a point of comparison between landmark-based and pixel-based recognition on real-world, free-living \ac{ISL} data. We further analyze the effects of vocabulary size and reduced frame rate, quantifying performance degradation relevant to mobile deployment. 
    }
\end{itemize}

%We will make \sysname available with the goal of enabling the broader research community to build robust, deployable, ubiquitous sign language recognition systems that serve deaf signers and their families in everyday life.
\changes{We make \sysname available with the goal of enabling the broader research community to build robust, deployable, ubiquitous sign language recognition systems that serve Deaf signers and their families in everyday life.}

\section{Background and Related Work}\label{sec:related}
\changes{Although sign language recognition has been studied extensively across datasets, models, and application contexts, research resources remain limited in the Indian context. }
%While sign language recognition has been studied extensively across datasets, models, and application contexts, they are limited in the Indian context. 
Prior work uses videos~\cite{popsign} and wearable devices~\cite{Jin2023SmartASL} for sign language recognition.   
%There is a vast majority or sign language resources that are of interest to the SIGCHI community. 
We restrict the discussion here to video-based sign language recognition. 
We first review prior work on sign language datasets, then focus on real-world mobile-based datasets, and finally, we explore \ac{ISL}-specific resources.

\subsection{Sign Language Recognition Datasets}\label{subsec:related_slr}
Researchers have proposed a wide range of datasets to support sign language recognition across languages such as American Sign Language~(ASL), \ac{CSL}, and Indian Sign Language~(ISL).  
% These datasets vary significantly in terms of vocabulary size, number of signers, recording conditions, and annotation quality. 
For \ac{ASL}, early datasets such as the American Sign Language Lexicon Video Dataset had very few repetitions per word, limiting their use for training machine learning models~\cite{Athitsos2008ASLLVD}. %researchers have introduced several large-scale datasets to support data-driven approaches. 
%One of the earliest dataset for \ac{ASL} was the American Sign Language lexicon video dataset~\cite{Athitsos2008ASLLVD}. 
%However, this dataset, as well as several other initial datasets, had very few repetitions per word, thus making it less useful for training machine learning models. 
Later datasets such as WLASL and MS-ASL improved on this by providing substantial numbers of repetitions per concept, collected from many signers,  often sourced from online videos~\cite{Li2020WLASL,joze2018ms}. 
%These datasets have enabled the development of deep learning models for sign recognition at scale. 
However, \changes{this reliance on web-collected data introduces variability in annotation and sign consistency.} %they often rely on web-collected data, which introduces variability in data collection quality, annotation quality, and sign consistency. 
To reduce the variability, datasets like ASL Citizen~\cite{desai2023asl}, Sem-Lex~\cite{kezar2023sem}, and Purdue RVL-SLLL~\cite{wilbur2006purdue} \changes{instead prioritize controlled, structured collection at smaller scale. } %have contributed to the development of sign language recognition systems by providing structured vocabularies and controlled data collected at a smaller scale.
In contrast, datasets such as PopSign ASL v1.0 adopt a more ecologically valid approach by collecting data using smartphones in real-world settings, balancing scale with deployment relevance~\cite{popsign}.

Beyond \ac{ASL}, \changes{similar patterns hold for other sign languages. 
For \ac{CSL}, DEVISIGN~\cite{chai2014devisign} and the CSL Dataset~\cite{huang2018attention} offer large, curated vocabularies under controlled recording conditions. } %researchers have worked on collecting datasets in other sign languages, such as \ac{CSL} to advance recognition models. 
% Notable examples include DEVISIGN dataset that provides a large vocabulary with multiple signers and are widely used for isolated and continuous sign recognition tasks~\cite{chai2014devisign}. 
% Similarly, the CSL Dataset focuses on curated vocabulary sets with consistent backgrounds and recording setups~\cite{huang2018attention}. 
The NationalCSL-DP dataset further extends this by incorporating a larger number of signers and structured annotations~\cite{jin2025large}, while CE-CNSL introduces continuous signing data for sentence-level recognition~\cite{zhu2024chinese}.
% These datasets often emphasize controlled data collection with consistent backgrounds and camera setups, enabling precise modeling but limiting environmental variability. 
% As a result, while they support algorithmic development, they may not fully capture the challenges of real-world deployment, which is of interest to the Ubiquitous Computing community. 
%Beyond \ac{ASL} and \ac{CSL}, researchers have developed datasets for various other sign languages, reflecting the growing global interest in sign language recognition. 
%For example, 
\changes{Other sign languages are represented by } datasets such as AUTSL~\cite{sincan2020autsl} and BosphorusSign22k~\cite{ozdemir2020bosphorussign22k} for Turkish Sign Language (TSL), LSA64 focuses on Argentine Sign Language (LSA)~\cite{quirogalsa64}\changes{, MM-WLAuslan for Australian Sign Language, and Slovo and Logos for Russian Sign Language~\cite{kapitanov2023slovo,ovodov2025logos}. Several other sign language datasets are summarized in Table~\ref{tab:full_dataset_comparison}. } 
% Similarly, datasets such as MM-WLAuslan~\cite{shen2024mm} and Sign4All~\cite{morillas2026sign4all} extend coverage to Australian and Spanish sign languages, respectively. 
% Russian Sign Language (RSL) datasets such as Slovo and Logos provide larger vocabularies with diverse signers~\cite{kapitanov2023slovo,ovodov2025logos}. Several existing datasets are listed in Table~\ref{tab:full_dataset_comparison}. 
% Table~\ref{tab:full_dataset_comparison} also includes additional datasets spanning diverse sign languages and modalities, such as K-RSL and FluentSigners-50 for Kazakh-RSL, KArSL and ArSL2018 for Arabic Sign Language, PHOENIX-2014 for German Sign Language, and isoGD for gesture recognition~\cite{sidig2021karsl, kapitanov2023slovo, latif2019arasl, koller2015continuous, adaloglou2021comprehensive,wan2016chalearn}. 
% While these datasets expand linguistic and modality coverage, many are collected in controlled environments or focus on limited aspects such as static gestures or continuous signing, and therefore do not simultaneously address scale, repetition, and real-world variability.
Despite this breadth, a common pattern persists across these datasets: many are collected in controlled environments or have few repetitions per class. 
% Consequently, while these datasets contribute to expanding linguistic coverage, they often do not simultaneously provide large-scale vocabularies, high repetition per word, and real-world data collection conditions. 
% This reinforces the broader need for datasets that balance scale, ecological validity, and usability for deployment, particularly in underrepresented languages such as \ac{ISL}.

% better wrapping columns (left-aligned instead of justified)
\newcolumntype{P}[1]{>{\raggedright\arraybackslash}p{#1}}

\begin{table*}[t]
\centering
\footnotesize
\setlength{\tabcolsep}{3.8pt} % tighter spacing → allows bigger font
\renewcommand{\arraystretch}{1.08} % slightly more vertical breathing room

\begin{tabular}{
P{2.6cm}   % Dataset
c           % Lang.
P{1.5cm}    % Type
c           % #Signs
c           % #Signers
P{1.2cm}    % #Videos
c           % Avg./Sign
P{2.8cm}    % Capture
}
\toprule
\textbf{Dataset} & \textbf{Lang.} & \textbf{Type} & \textbf{\#Signs} & \textbf{\#Signers} & \textbf{\#Videos} & \textbf{Avg. Videos/Sign} & \textbf{Capture Source} \\
\midrule

WLASL2000~\cite{Li2020WLASL} & ASL & Word & 2,000 & 119 & 21,083 & 10.5 & Web \\
MS-ASL~\cite{joze2018ms} & ASL & Word & 1,000 & 222 & 25,513 & 25.5 & Web \\
ASL Citizen~\cite{desai2023asl} & ASL & Word & 2,731 & 52 & 83,399 & 30.5 & Webcam \\
Sem-Lex~\cite{kezar2023sem} & ASL & Word & 3,149 & 47 & 84,000 & 26.7 & Studio, RGB Camera \\
Purdue RVL-SLLL~\cite{wilbur2006purdue} & ASL & Word & 104 & 14 & 4,550 & 43.8 & Studio, Multiple Cameras \\

%ASL-HG~\cite{pranto2026comprehensive} & ASL & Fingerspell / Static & 36 & 10 & 36,000 & 1000.0 images & Smartphone images \\
PopSign ASL v1.0~\cite{popsign} & ASL & Word & 250 & 47 & 214,326 & 857.3 & Free-Living, Smartphone \\

DEVISIGN-D~\cite{chai2014devisign} & CSL & Word & 500 & 8 & 6,000 & 12.0 & Studio, Kinect \\
NMFs-CSL~\cite{hu2021global} & CSL & Word & 1,067 & 10 & 32,010 & 30.0 & Free-Living, Smartphone \\
CSL Dataset~\cite{huang2018attention} & CSL & Word & 500 & 50 & 125,000 & 250.0 & Studio, Kinect \\
NationalCSL-DP~\cite{jin2025large} & CSL & Word & 6,707 & 10 & 134,140 & 20.0 & Studio, Multiple Cameras \\
CE-CNSL~\cite{zhu2024chinese} & CSL & Continuous & 3,515 & 12 & 5,988 & 1.7 & Free-Living, Smartphones and Tablets \\

AUTSL~\cite{sincan2020autsl} & TSL & Word & 226 & 43 & 38,336 & 169.6 & Semi Free-Living, Kinect \\
BosphorusSign22k~\cite{ozdemir2020bosphorussign22k} & TSL & Word & 744 & 6 & 22,542 & 29.6 & Studio, Kinect \\

INCLUDE~\cite{include} & ISL & Word & 263 & 7 & 4,287 & 16.3 & Studio, RGB Camera \\
CISLR~\cite{joshi2022cislr} & ISL & Word & 4,765 & 71 & 7,050 & 1.5 & Webcam \\
FDMSE-ISL~\cite{patra2024hierarchical} & ISL & Word & 2,002 & 20 & 40,033 & 20.0 & Studio, Multiple Cameras \\
iSign (ISL)~\cite{joshi2024isign} & ISL & Continuous & 118,000+ & -- & 118,000+ & 1 & Web \\

LSA64~\cite{quirogalsa64} & LSA & Word & 64 & 10 & 3,200 & 50.0 & Controlled Indoor and Outdoor, RGB Camera \\
MM-WLAuslan~\cite{shen2024mm} & Auslan & Word & 3,215 & 73 & 282,000 & 87.7 & Studio, Multiple RGB-D\\

Sign4all (LSE)~\cite{morillas2026sign4all} & LSE & Word & 24 & 24 & 7,756 & 323.2 & Studio, Kinect \\
Slovo~\cite{kapitanov2023slovo} & RSL & Word & 1,000 & 194 & 20,000 & 20.0 & Free-Living, Smartphone/Laptop Camera \\
Logos~\cite{ovodov2025logos} & RSL & Word & 2,863 & 381 & 199,668 & 69.7 & Crowdsourced, Smartphone \\

K-RSL~\cite{imashev2020dataset} & Kazakh-RSL & Continuous & 600 & 10 & 28,250 & 47.0 & Studio, Webcam \\
FluentSigners-50~\cite{mukushev2022fluentsigners} & Kazakh-RSL & Continuous & 173 & 50 & 43,250 & 250.0 & Studio, Webcam\\

Alabib-65~\cite{khellas2023alabib} & Algerian SL & Word & 65 & 41 & 6,238 & 96.0 & Free-Living, Smartphones and Tablets \\
KArSL~\cite{sidig2021karsl} & Arabic SL & Word & 502 & 3 & 75,300 & 150.0 & Studio, Kinect \\
ArSL2018~\cite{latif2019arasl} & Arabic SL & Static & 32 & 40 & 54,049 & 1689.0 & Semi-Controlled, Camera \\

LSFB-ISOL~\cite{fink2021lsfb} & Belgian SL & Word & 85 & 85 & 69,512 & 817.8 & Studio, Camera \\
PSL (Kinect)~\cite{oszust2013polish} & Polish SL & Word & 30 & 1 & 300 & 10.0 & Studio, Kinect \\

PHOENIX-2014~\cite{koller2015continuous} & DGS & Continuous & 1,081 & 9 & 7,096 & 6.6 & Web \\
GSL~\cite{adaloglou2021comprehensive} & Greek SL & Continuous & 310 & 7 & 10,290 sent./ 40,785 gloss & -- & Studio, Kinect \\

Multi-VSL~\cite{dinh2025sign} & Vietnamese SL & Word & 1,000 & 30 & 84,000 & 84.0 & Studio, Multiple camera \\
ISLR101~\cite{ranjbar2025islr101} & Iranian SL & Word & 101 & 10 & 4,614 & 45.7 & Free-Living, Camera \\

isoGD~\cite{wan2016chalearn} & Chinese Gesture & Gesture & 249 & 21 & 47,933 & 193.0 & Studio, Kinect \\

JSL-DC~\cite{takaki2026jsldcwordleveljapanesesign} & JSL  & Word & 270 & 19 & 36,705& 135.94 & Free-Living, Tablet \\

\midrule
\textbf{\sysname (Ours)} & \textbf{ISL} & \textbf{Word} & \textbf{500} & \textbf{15} & \textbf{86,906} & \textbf{173.81} & \textbf{Free-Living, Tablet} \\
\bottomrule
\end{tabular}
\vspace{0.2in}
\caption{Comparison of available sign language datasets. Most datasets are collected in controlled environments and provide limited repetitions per word. \sysname is one of the largest in terms of number of videos per word, substantially higher than all other existing \ac{ISL} datasets.}
\label{tab:full_dataset_comparison}\vspace{-0.2in}
\end{table*}

\subsection{Real-world and Mobile Sign Language Datasets}
Recent work in sign language recognition has increasingly emphasized ecological validity by moving beyond controlled laboratory settings. % to data collected in real-world environments. 
%In particular, mobile and ubiquitous sensing platforms enable capturing variability in background, lighting, and user behavior that is critical for deployment. 
A prominent example is \popsign~\cite{popsign}, which %introduces a large-scale American Sign Language (ASL) dataset collected using smartphones in everyday settings. \popsign demonstrated 
demonstrates that incorporating real-world variability during data collection can significantly improve the robustness of recognition models, particularly in signer-independent scenarios. 
Several other works have leveraged large-scale sign language videos sourced from the web to capture real-world variability. 
Datasets such as WLASL~\cite{Li2020WLASL}, ChicagoFSWild~\cite{shi2018american}, ASL Citizen~\cite{desai2023asl}, and MS-ASL~\cite{joze2018ms} are constructed from online video platforms and contain diverse signers, backgrounds, and recording conditions. 
%Similarly, ASL Citizen adopts a participatory approach by collecting sign language videos from contributors in unconstrained environments, further increasing diversity and scale~\cite{desai2023asl}. 
All these datasets %provide scale and diversity by utilizing naturally occurring content. 
%However, they 
are primarily \ac{ASL} datasets and were not collected using mobile devices or with a deployment scenario in mind, which limits their applicability to building real-time interactive systems.

In contrast to efforts in \ac{ASL}, comparable efforts for \ac{ISL} remain limited. 
Existing \ac{ISL} datasets are predominantly collected in controlled environments~\cite{islrtc,include}, with constrained recording setups and limited repetitions per word. 
% As a result, they do not adequately capture the diversity of signing styles, environmental conditions, and user behaviors encountered in free-living scenarios. 
% This gap motivates the need for large-scale, real-world ISL datasets that are explicitly designed to support deployment in practical applications.

\subsection{ISL-Specific Dataset and Resources}

Compared to %well-resourced sign languages such as 
\ac{ASL}, datasets for \ac{ISL} are fewer and smaller (Table~\ref{tab:full_dataset_comparison}). 
%Table~\ref{tab:full_dataset_comparison} summarizes representative ISL datasets, including the 
The INCLUDE dataset~\cite{include}, ISLRTC~\cite{islrtc}, CISLR~\cite{joshi2022cislr}, and FDMSE-ISL~\cite{patra2024hierarchical} are the main datasets of isolated words. 
\changes{INCLUDE, ISLRTC, and FDMSE-ISL were recorded in controlled settings, with up to 20 videos per word.
CISLR has a large vocabulary but only about 1.5 videos per word. } 
More recent efforts have expanded ISL resources beyond isolated word recognition. 
For example, ISLTranslate~\cite{joshi2023isltranslate} introduces a continuous ISL-to-English translation dataset, while iSign~\cite{joshi2024isign} provides a large-scale benchmark with over 100k video-text pairs and multiple downstream tasks. 
%These datasets have advanced ISL research by improving vocabulary coverage and enabling new tasks such as translation and multimodal learning.
% Despite these advances, existing \ac{ISL} datasets exhibit notable differences in their design and intended use. 
% Early datasets such as ISLRTC~\cite{islrtc} and INCLUDE~\cite{include} focus on isolated word recognition under controlled settings, \changes{while} %typically with limited vocabulary and repetitions per class. 
% %In contrast, datasets such as 
% CISLR~\cite{joshi2022cislr} and iSign~\cite{joshi2024isign} prioritize scale, offering large vocabularies and diverse samples aggregated from multiple sources. 
These datasets are not explicitly structured to provide consistent repetitions per word across signers. 
\changes{This limitation makes it hard to study how training data size affects recognition and how well models work for new signers. }
% Overall, existing ISL datasets either emphasize controlled data collection with limited scale~\cite{islrtc,include,patra2024hierarchical} or large-scale aggregation without structured repetition~\cite{joshi2024isign,joshi2022cislr}. 
 To the best of our knowledge, no existing ISL dataset simultaneously provides large vocabulary coverage, consistent repetitions per class, data collected in free-living environments, and recordings captured using commodity mobile devices, in the manner of \popsign~\cite{popsign}. 
% \changes{This gap motivates the dataset introduced in the next section.}
% This gap highlights the need for datasets that balance scale, structured data collection, and realistic capture conditions to support the development and evaluation of deployable sign language recognition systems.

\section{Dataset Design}\label{sec:datasetdes}

%one must first identify the vocabulary to use. 
%In this section, we describe the approach for choosing the vocabulary for the study, as well as the data collection design. 
This section describes the vocabulary, the data collection pipeline, and the design decisions behind them.

\begin{table}[t]
\centering
\setlength{\tabcolsep}{5pt}
\begin{tabular}{c >{\raggedright\arraybackslash}p{5.7cm} c}
\toprule
\textsc{S.No.} & \textsc{Category} & \textsc{Count} \\
\midrule
1  & Actions \& Verbs                         & 52 \\
2  & Animals                                  & 28 \\
3  & Body, Health \& Personal Care            & 30 \\
4  & Clothing \& Accessories                  & 17 \\
5  & Colours \& Visual Attributes             & 12 \\
6  & General Adjectives \& Qualities          & 47 \\
7  & Emotions \& Mental States                & 10 \\
8  & Education, Communication \& Language     & 19 \\
9  & Food \& Drink                            & 24 \\
10 & Home \& Household Items                  & 22 \\
11 & People, Family \& Social Roles           & 49 \\
12 & Society, Law, Money \& Public Life       & 23 \\
13 & Nature \& Environment                    & 24 \\
14 & Places \& Transport                      & 34 \\
15 & Sports, Games \& Recreation              & 11 \\
16 & Technology, Media \& Tools               & 30 \\
17 & Time, Function Words \& General Concepts & 68 \\
\midrule
\multicolumn{2}{r}{Total Word Count} & \textbf{500} \\
\bottomrule
\end{tabular}
\caption{ Distribution of 17 semantic sign categories in the \sysname dataset.\label{tab:datasetSummary17}}
\vspace{-0.3in}
\end{table}

 \subsection{Vocabulary Design}\label{subsec:vocab}
% The vocabulary in \sysname was designed to balance linguistic coverage, real-world relevance, and compatibility with prior work. 
\changes{Each item in \sysname is an ISL sign labeled with an English gloss, which we call a ``word''. 
The vocabulary has 500 words in 17 semantic categories (Table~\ref{tab:datasetSummary17}), including India-specific signs such as ``Samosa'' and ``Bullock Cart''. 
Of the 500 words, 317 are signed using two hands and 183 are signed using one hand. }

\changes{We built the vocabulary in three steps, keeping a word only if \ac{ISLRTC}~\cite{islrtc} had a validated reference video for it. 
First, we started from the full INCLUDE vocabulary~\cite{include}. 
We kept the 196 words that had an \ac{ISLRTC} video. 
Second, we added  MacArthur–Bates \ac{CDI} words under the same constraint~\cite{mbcdi}. 
This process contributed 169 words, of which 100 were new words and 69 were already in INCLUDE. 
The CDI is a list of early, everyday vocabulary that \popsign also draws on~\cite{popsign}. 
To our knowledge, no \ac{CDI} adaptation exists for \ac{ISL}, so we use it only to suggest concepts, not sign forms. 
Third, four Deaf teachers and a sign language interpreter added the remaining {204} words.
Each word was either selected by the teachers or proposed by the interpreter, while ensuring that the suggested word had a corresponding \ac{ISLRTC} video. 
The complete word list is available in Appendix~\ref{sec:LoW}. 
}

\noindpar{Synonyms and Homonyms: } 
\changes{Before data collection, two members of the research team, in consultation with a registered ISL interpreter, merged synonyms across the three sources and kept one word for each, such as `Aeroplane' for `Plane' and `Airplane'. 
Despite this, 8 sets spanning 19 signs were missed and identified after data collection. 
We list these words in Appendix~\ref{sec:LoW}.  
We define the terms by the observed signs in our dataset, not in the strict linguistic sense used for spoken languages. 
Synonyms are English words with related meanings that share one ISL sign, such as `Lady', `Female', and `Woman'. 
Homonyms are English words with different meanings that share one ISL sign, such as `It', `This', and `That'. 
%Prior work reports the same for \ac{ASL}~\cite{joze2018ms}. 
%Homonyms are different English words that the \ac{ISL} reference dictionary signs exactly the same, such as {`Next', `After'} or {`What', `Why'}. %, {`Over', `Finish'}, {`Few', `Some'}, and {`Large', `Lot'}.
% Near-homonyms  are English words whose signs look similar but differ slightly.
% For example, `Eat' and `Cute' use the same handshape, with all fingertips touching, but the hand moves to the mouth for `Eat' and to the cheek for `Cute'. %are English words whose signs look similar but differ slightly, such as {`Glove', `Gloves'}. % and {`It', `This', `That'}. 
`Glove' and `Gloves' are singular and plural forms. 
Another case involves `Byte' and `Bite'. 
\ac{ISLRTC} has separate reference videos for them, but multiple signers took `Byte' to be a typographical error for `Bite' and signed it as such. 
We merge each set into a single class, resulting in 489 classes for all our experiments. 
The release marks these sets, so future work can use either all 500 words, or our merged 489 classes. 
}

\subsection{Data Collection Design}\label{subsec:design}
\begin{figure}[t]
    \centering
    \includegraphics[width=1\textwidth]{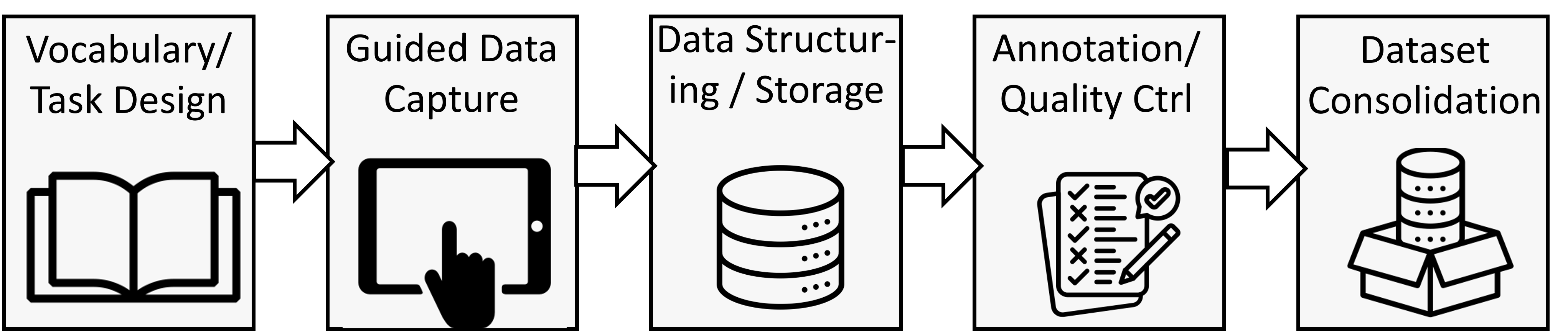}
    \caption{Overview of the \sysname data collection pipeline. The process spans five stages: vocabulary and task design, guided data capture, data structuring and storage, annotation and quality control, and dataset consolidation for downstream use. }
    \label{fig:pipeline}
\end{figure}

We designed a structured data collection pipeline to enable scalable, real-world capture of \ac{ISL} from Deaf signers. 
The pipeline consists of five stages: 
    (1)~Vocabulary and task design, (2)~Guided data capture, (3)~Data structuring and storage, (4)~Annotation and quality control, and (5)~Dataset consolidation. 
Figure~\ref{fig:pipeline} illustrates the workflow.

\noindpar{Vocabulary and Task Design:}
We curated a vocabulary of 500 \ac{ISL} words \changes{(described in Section~\ref{subsec:vocab})} spanning multiple semantic categories, ensuring coverage of everyday communication and compatibility with prior datasets. 
Each signer was assigned up to 12 repetitions per word to capture both intra- and inter-signer variability\changes{, as well as to capture device-handling variability  that a mobile-deployed model would encounter across different users.}

\noindpar{Guided Data Capture:} 
Signers \changes{recorded signs }%performed the data collection 
using a prompt-driven mobile application that presented reference videos and target words in structured sessions (details in Section~\ref{subsec:software}). 
% Participants recorded the signs in structured sessions using a custom developed app (details in Section~\ref{subsec:software}). 
This ensured consistent data capture \changes{while allowing signers to change environments or pause as needed, balancing ecological validity with controlled task execution. } %and participants had the flexibility to change environments or stopping in case they felt exhausted. 
% This design balances ecological validity with controlled task execution. 

\noindpar{Data Structuring and Storage: } 
The recorded videos were organized into session-level files in both local storage and cloud storage\changes{, alongside metadata capturing interaction timestamps and word order. This metadata was later used to segment sessions into word-level clips. } 
% In addition to the videos, the metadata of the session, which captures interaction timestamps and word order, was also stored. 
% We later segmented the session recordings into word-level clips using the recorded metadata.
% Later, we executed a script that split the session into individual videos, where one video captured the sign for one word. 
% This splitting was done using the metadata information that the software captured. 

\noindpar{Annotation and Quality Control: } 
Two authors reviewed segmented videos using a custom annotation tool to ensure correctness and usability. 
If the annotators had concerns about a segment, they flagged it for validation by the sign language interpreter. 
If the signer pressed the start button and did not perform a gesture, the annotators marked the video for discarding. 

\noindpar{Dataset Consolidation: } The final dataset consists of clean, segmented videos \changes{organized }%that participants captured in free-living setting. 
%We have organized the dataset to allow seamless usage by dividing the data at a 
per-signer level, and per-word level. % inside the user folder. 
We created a separate mapping file to identify which videos belong to the train  and test dataset. 
\changes{Details of the same can be found in Appendix~\ref{sec:filestruct}.} 
%The final dataset consists of cleaned and structured video samples organized for downstream use. 

\subsection{Design Decisions and Practical Considerations} \label{subsec:designdecisions}
%The design of \sysname is guided by the goal of balancing ecological validity, scalability, and data consistency. 
\sysname balances ecological validity, scalability, and data consistency. 
In the data collection process, signers collected a large portion of the data in free-living environments using a commodity tablet device, enabling natural variability in lighting, background, and user behavior. 
While this introduces noise and variability, \changes{it is worthwhile given our goal of reflecting deployment conditions. }%it better reflects deployment conditions.

\noindpar{Deaf signers: } We collected data from Deaf signers whose primary language is sign, rather than hearing participants or participants who learned sign for this study. 
Deaf signers exhibit natural articulation and variation, which are critical for building systems that generalize to real-world users~\cite{bragg2019sign}. 
This is analogous to learning a spoken language from a fluent everyday speaker rather than someone who has only learned it from a book. 

\noindpar{\changes{Tablet Capture: }} \changes{We chose a tablet because it is a commodity mobile device. 
While smartphones might be the more prevalent mobile device, tablets rest on a stand, which keeps framing stable and leaves both hands free, unlike a handheld smartphone. 
A tablet screen is also large enough to show the collection interface and the signer's video for reference at the same time. 
We used a single tablet model for all signers, so that differences across signers and environments come from behavior and surroundings, not from camera hardware, sensor quality, or compression.
One must note that our use of tablets to capture data does not rule out the use of smartphones. 
We expect games and applications built on this dataset (Section~\ref{subsec:appFuture}) to run on tablets first and on smartphones as the models mature, and extending collection to multiple device types is a natural direction for future work. 
We decided this strategy in consultation with the creators of the \popsign dataset and PopSignAI sign recognition-based game. 
Even though their dataset was created with only one model of smartphone, the resulting recognition system works well across many Android and iPhone models.}

% \noindpar{\changes{Device Consistency: }} \changes{\sysname was collected using a single tablet model across all signers. 
% This was a deliberate choice to isolate the free-living environmental and behavioral variability central to this dataset from variability introduced by differences in camera hardware, sensor quality, or compression across devices. 
% Holding the device constant lets us attribute performance differences across signers and environments to genuine behavioral and environmental variation rather than device-specific artifacts. 
% We view this as a first step toward free-living ISL data collection; extending to multiple device types is a natural direction for future work, complementing the cross-signer and cross-environment variability already captured here. }\hey{merge with using digital tablets}

\noindpar{Reference video selection: }\ac{ISL} has \changes{multiple regional variants for many signs; we do not aim to standardize the language, and selected \ac{ISLRTC} as our reference source for consistency and scalability~\cite{islrtc}. 
Using \ac{ISLRTC} reference videos ensures reliable ground-truth labeling, but it comes with a tradeoff~--~signers were guided toward a specific sign form for each concept, which may reduce the natural lexical variation seen in fully spontaneous signing, as also informally mentioned by some sign language teachers. 
One must note that timing, articulation, and non-manual behaviors still varied naturally across repetitions and signers. 
This reflects two distinct kinds of realism captured by our design: (i)~free-living conditions capture realism in the environment and (ii)~behavior of signing, while reference-video prompting sacrifices some realism in lexical choice for reliable, consistent labels. 
We see broadening this to capture spontaneous lexical variation across regions and dialects as a natural next step for future data collection. 
}%multiple variants of signs with the same meaning, and we do not focus on standardizing the language. 

\noindpar{Repetitions: } Finally, we included multiple repetitions per word and addressed linguistic ambiguities such as synonyms and homonyms by consolidating labels where appropriate. 
These decisions ensure both robustness for machine learning models and clarity for downstream usage.
\section{Method}\label{sec:method} 
We next describe \changes{the hardware and software used, the participant recruitment process, and the recording procedure. }%the method and data collection process for creating the dataset, including  details of devices and software, participant recruitment process, and recording strategy. 

% \hey{This section details data collection protocols such as apparatus, participants (inclusion/exclusion criteria), duration, and environments. The authors may include technical and scientific aspects related to tools, procedures, and best practices which enabled the dataset to be collected and curated. Following the IMWUT’s policy on Ethics, the authors should explicitly include the ethics statements in the manuscript; i.e., the authors complied with their institutional ethical regulations, and informed consent that the dataset will be publicly released was obtained from all the participants. Any supplementary data that are useful for further research analyses are welcome (e.g., challenges and dropouts in data collection and anonymized video data associated with IMU-based activity datasets).}

% \begin{figure}[h]
%     \centering
%     \includegraphics[width=1.1\textwidth]{isl-1-Page-5.drawio.png}
%     \caption{ISL-workflow}
%     \label{fig:convergence_comparison}
% \end{figure}

\subsection{Hardware and Software Details}\label{subsec:software}
\noindpar{Hardware:} 
Data for \sysname was collected using the Lenovo M11 tablet with 8 GB RAM and 128 GB ROM~\cite{lenovo_tab_m11_psref}\changes{, running Android 15 on a MediaTek G88 processor.} 
%The device has a MediaTek G88 processor and runs the Android 15 Operating System.  
It has two cameras -- a rear camera capable of capturing at 13~MP, and a front-facing (selfie) camera capable of capturing data at 8~MP. 
\changes{We used the selfie camera, capable of 8 MP capture, recording at 1920 $\times$ 1080 pixels resolution, 30~fps, and a bitrate of 30,000~Kbps. 
A 15-minute session recorded in this configuration produced around 380~MB of video, though this varies with environmental conditions and compression. 
Videos were stored on the device in .mp4 format. 
Participants were provided a tablet stand to enable stable placement during recording. 
}
% In the data collection process, we utilized videos captured by the front camera. 
% The videos were of  1080p , i.e., 1920 $\times$ 1080 pixels in dimension, and we captured them at a frame rate of  at 30~fps, and a bitrate of 30,000~Kbps. This setting resulted in high quality video capture. 
% Anecdotally, we observed that a 15~minute video captured by a participant in a room setting resulted in a video size of approximately 380~MB (15-minute is our chosen session duration). 
% Of course, this number will change based on environmental conditions and changes in compression techniques. 
% All videos were stored in the device storage in .mp4 format. 
% To enable placing the device on a table while collecting the data, participants were provided with a tablet stand that they placed onto the table. 

\begin{figure}[t]
    \centering
    \includegraphics[width=0.85\linewidth]{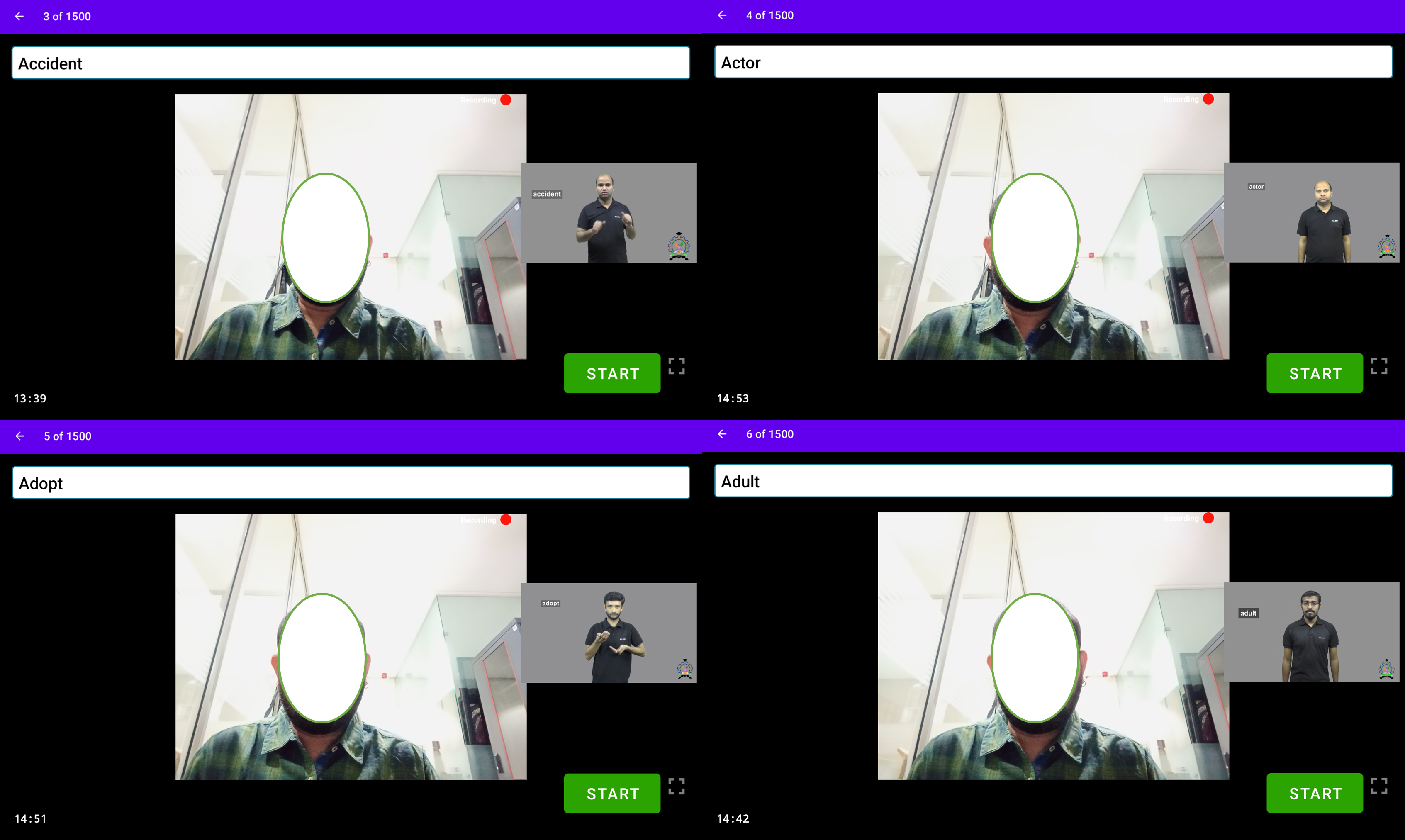}
    \caption{Screenshots of the RecordTheseHands application while capturing different signs. In the dataset the face is not obscured.}    \label{fig:rth}
\end{figure}

\noindpar{Software:} \sysname's data collection process is \changes{adapted from} the PopSign V1.0 team's \changes{application, RecordTheseHands, which the PopSign authors shared with us and which we modified for our setting.} %~\cite{popsign}. 
%We reached out to the authors of PopSign V1.0, who kindly shared the data collection process that they used.  
%They mentioned that they had an updated version of the application called RecordTheseHands, and shared the same with us. 
%They also provided access to an updated version of the application called RecordTheseHands, which we updated for use in our study. 
Figure~\ref{fig:rth} presents screenshots of the application used by the signers during the data collection process. 
The screenshots were captured by one of the paper's authors in our laboratory. 

\changes{The application presents signers with reference videos and target words. These words are drawn from ISLRTC~\cite{islrtc}. The application requires a pre-uploaded list of signs for signers to perform, which, in our case, consisted of 6,000 word prompts (12 repetitions of 500 words) per signer. 
Signers initiated recording via a start button~(green button in the bottom right corner in Figure~\ref{fig:rth}), performed the sign, and swiped right to proceed; the swipe was enabled only after the start button was pressed, allowing precise identification of sign boundaries. 
Recordings were organized into sessions of up to 15 minutes, reducing lengths of incomplete or idle recordings if a signer started the app without signing. }

\changes{We made three modifications to adapt the original smartphone-oriented application for tablet use in our setting. 
First, since signers did not reliably have Wi-Fi access, we replaced the original `\textit{upload after every session}' behavior of RecordTheseHands with local storage on an SD card and opportunistic or manual upload. 
Second, since tablet and smartphone camera placement differ, the landmark coordinates were different; we adjusted our video extraction process to enable tablet usage. 
Third, since \popsign  (and RecordTheseHands) was designed for single-handed \ac{ASL} signing, we adapted the setup to support two-handed ISL signs, instructing signers to place the tablet on the provided stand so both hands remained free during recording.  }

\subsection{Ethics and Privacy}\label{subsec:ethics}
This research was conducted after receiving approval from the institutional ethics board (IRB) of the authors’ organizations; the approval permits public release of the dataset. 
A registered sign language interpreter was \changes{present throughout the data collection process to ensure clear communication between the Deaf signers and the hearing research team. } %always available during the data collection process to ensure there was no disconnect between the deaf signers and the hearing researchers. 
%Overall, we reached out to 16 participants, one of whom dropped out even before starting the data collection. 
All participants read and signed an IRB-approved consent form before participating. 
They were informed of their right to withdraw from the study at any time. 
Prior to reviewing the consent form, the interpreter explained the study’s objectives and participants’ rights in sign language. 
All 15 participants received \rupee 5,000 ($\approx$ US\$56) each as compensation for performing up to 6,000 signs. 
The recording process took an average of 6-7 hours in total and could span over multiple days. 

\changes{Participants were informed, in writing and via the interpreter, that their video, including their face, which is not obscured in the released data, would be made publicly available under a CC-BY 4.0 license. 
The research team explained, in lay terms, what this license permits, which permits broad reuse of the data by third parties and for commercial purposes, without requiring further permission from participants or the authors. 
Participants were informed that they may request their data be removed from future releases of the dataset at any time after the study, and we are committed to honoring such requests. 
However, participants were also informed that copies of the dataset already downloaded by third parties prior to a removal request cannot be recalled or deleted. 
Participants did not review the released data, since the recorded sessions had to be segmented and organized first.
Any participant can request to see their data at any time. 
}

%The dataset will be released under a Creative Commons CC-BY 4.0 license, allowing both academics and industry to use it. The participants have been informed in writing (through the consent form), as well as via the sign interpreter that their data would be made available publicly, to which they agreed. 
\changes{In addition to the CC-BY 4.0 license, we publish a dataset card alongside the release (\url{https://huggingface.co/spaces/bsenselab/ISL-Connect-DataCard}) following the format used by \popsign~\cite{popsign}. 
The card documents the dataset's intended and unsuitable use cases, sensitive data fields, collection methodology, known risks and mitigations, and participant demographics at a level of granularity that preserves privacy.  
%In particular, the card will state that \sysname should not be used to establish a standardized form of ISL, and will document the dataset's participant demographics at a level of granularity that preserves privacy. 
It states that \sysname should not be used to establish a standardized form of \ac{ISL}.
}

The reference signs for this collected data were selected from the signs made available by \ac{ISLRTC}~\cite{islrtc},  %it should be noted that this dataset should not be used for establishing a standard for \ac{ISL}. 
%\ac{ISLRTC} is 
an autonomous center of the Indira Gandhi National Open University (IGNOU), Delhi established by the Ministry of Social Justice and Empowerment. 
We must acknowledge that there are various dialects of \ac{ISL}, and the signs we used are primarily the version provided by \ac{ISLRTC}. 
We observed differences in signs for some words in other \ac{ISL} datasets, such as INCLUDE~\cite{include}. %, and do not aim to establish a standard for \ac{ISL}. 

\subsection{Study Participants}\label{subsec:participants}
We created this dataset using recordings from Deaf signers with at least 10 years of signing experience. 
Exclusion criteria for this study were signers who were not medically deaf or who did not consider sign their primary language. 
%To collect the data, the research team obtained the approval from authoritative person of an autonomous organization that provides education to deaf and hard of hearing individuals and visited the regional center. 
%This center is supported by the local state government and the state university. 
To identify participants, the research team obtained approval from an autonomous organization providing education to deaf and hard-of-hearing individuals, supported by the local state government and state university. The team visited its regional center. 
Prior to the study, we engaged a sign language interpreter affiliated with the institute to support communication with the prospective participants. 
We interacted with 16 students in the center, of whom 15 agreed to participate. 
Among the 15 students, 4 students identified themselves as males, while 11 identified themselves as females. 
14 of the 15 students were right-handed, while 1 female participant was left-handed.

\begin{figure}[t]
    \centering
    \includegraphics[width=1.0\textwidth]{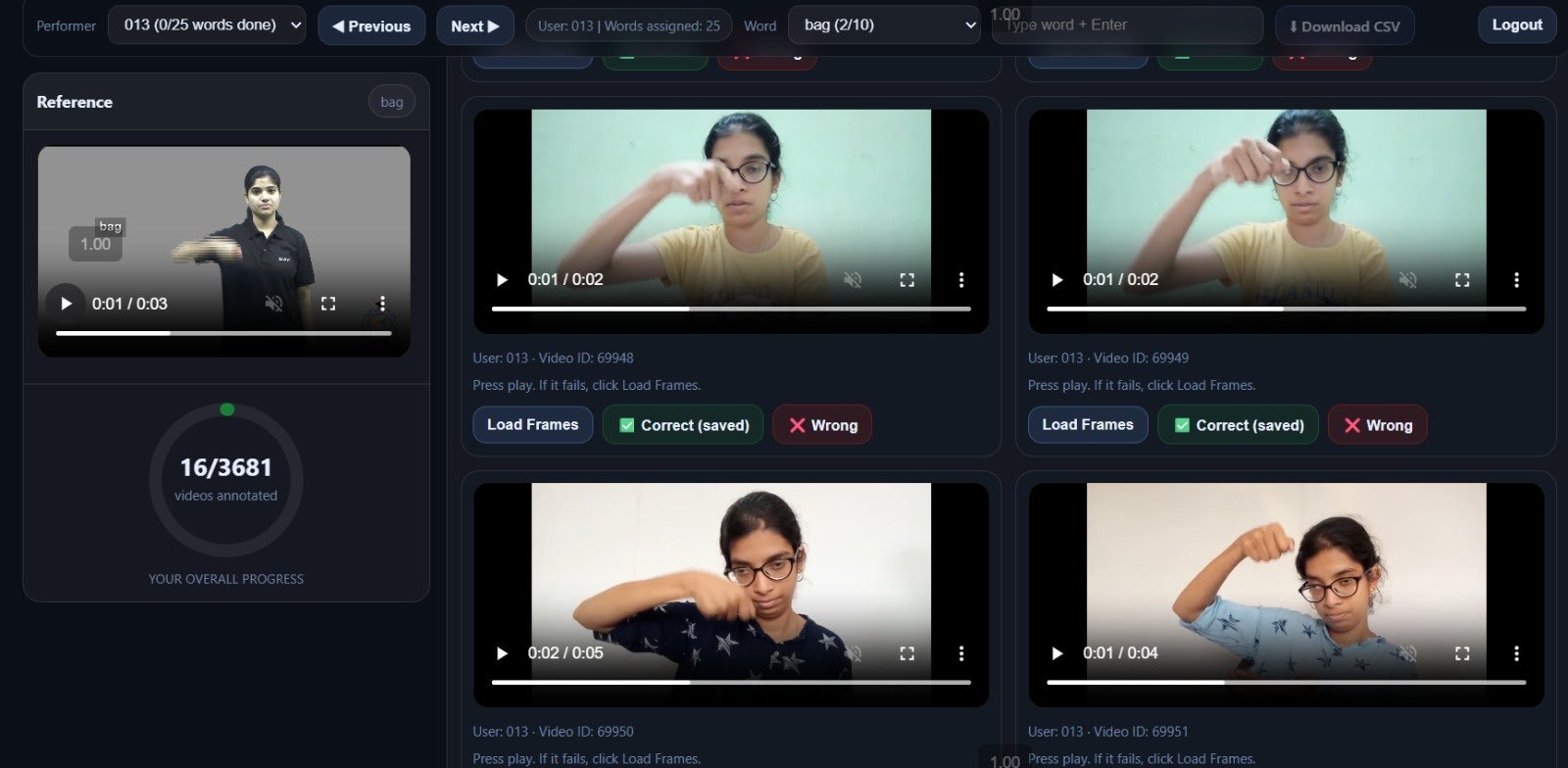}
    \caption{Screenshot of the annotation tool we developed. This tool supports three modes: the viewer mode, the annotator mode and the admin mode. }    \label{fig:annotation}
\end{figure}

\subsection{Data Collection Setup and Procedure}\label{subsec:setup}
\changes{Data collection proceeded in two phases per signer. }
On the first day, %the team visited the center and interacted with the 15 participants with the help of the sign interpreter. 
% The participants were explained details of the user study that the research team planned to conduct. 
% They were made aware that their videos would be recorded and made publicly available under the CC-BY 4.0 license. 
% The research team gave a lay-person explanation of what the license meant. 
% The release of the dataset under the CC-BY 4.0 license has also been approved by our institutes ethics board (equivalent of the IRB). 
% After providing the details, participants were asked to sign the consent form. 
% They were also made aware that they could leave the study at any time they intended. 
\changes{signers completed one round of recording all 500 words (one repetition each) in a supervised laboratory setting, following the consent and app walkthrough described in Sections~\ref{subsec:ethics} and \ref{subsec:software}, respectively. }
% After signing the consent form, the signed interpreter demonstrated the usage of the RecordTheseHands application (see Section~\ref{subsec:software} for details about the application). 
% Students were asked to question anything they did not understand. 
% Once done, students were requested to sit in the laboratory and collect one round of 500 words in the laboratory setting. 
The data collection in the laboratory setting provided two benefits: (i)~signers became familiar with using the application. They asked questions in case of doubts, and (ii)~the research team could observe if there were any issues in the data collection process.

\changes{Following the lab session, signers completed the remaining 5,500 recordings independently, at their own pace, under conditions of their choosing. }
% After the 500 word data collection in the in-laboratory setting, participants were instructed to collect the remaining 5,500 signs at their own pace, under conditions of their choosing. 
% They were not given any specific time frame to complete the data collection. 
% However, they were instructed to inform the research team once they completed recording 3,000 words 
\changes{Signers were asked to notify the research team after completing 3,000 words (the 3,000 words included the 500 words collected in the laboratory), at which point the team collected the tablet from the signer, extracted the recorded videos, and returned it so signers could continue }%so that the research team could visit the participant, collect the tab, extract the recorded videos and return back the tabs to the participants, who could continue 
collecting the remaining videos. 
\changes{This interim extraction step guarded against data loss from on-device storage constraints. }
Signers were free to stop recording after completing 5,500 videos, which comprise 500 in-lab videos and $2{,}500 + 2{,}500$ free-living videos. 
%This data extraction halfway through the study was done to ensure that we did not lose any data due to storage constraints. 
Signers could voluntarily collect up to 500 additional recordings. 
Signers took between 14 days and 21 days to complete the entire data collection. 
% While the original RecordTheseHands application allowed users to connect to the Wi-Fi and upload the data, we identified that most participants did not have an unlimited broadband connection at home. 
% Thus we modified the app so that it could help collect data in the offline mode. 

In the lab, members of our research team extracted \changes{individual word-level clips from each 15-minute session recording, using interaction timestamps to identify sign boundaries~(details in Section~\ref{subsec:software}). }
% the videos from the tablets. 
% Each video segment was of up to 15 minutes duration. 
% Using a script, we obtained the timestamps from the meta-data of the video recordings. 
% Specifically, when the user presses the start button, we determine the start of a clip and the swipe gesture once the sign is completed indicated the end of the video. 
% Using these timestamps, individual word-level videos were extracted from the 15 minute segment. 
Using an in-house developed annotation tool \changes{(which supports three modes: a viewer mode for browsing the dataset, an annotator mode for validating or invalidating individual clips, and an admin mode for overseeing the annotation process)}, the \ac{ISL} interpreter reviewed the videos to determine their validity. 
Figure~\ref{fig:annotation}  presents a screenshot of the annotator mode of the annotation tool. %, where an annotator could validate or invalidate a video.  

% In addition, the tool allows an admin mode to review the data annotation process and a viewer mode to view the dataset. Once video quality was ensured, we extracted landmarks, which are described in Section~\ref{subsec:landmarkExtraction}. 

\section{Dataset Description} \label{sec:dataset}
% \hey{- This section will provide preliminary validation results. The range of dataset validation includes descriptive statistics, baseline statistical analyses, or machine learning results, but any type of data analysis that demonstrates its value and validity will be sufficient. 
% Discussion - This section includes usage notes that illustrate the usefulness of the datasets by expanding the aforementioned rationales for this new dataset, as well as the potential limitations of the dataset. }

% \begin{figure}[t]
%     \centering
%     \includegraphics[width=1.1\textwidth]{Images/Slide1.PNG}
%     \caption{ISL-Overview}
%     \label{fig:convergence_comparison}
% \end{figure}

We next provide a detailed description of the \sysname dataset, including its scale, variability, and data format, to facilitate understanding and reuse.

\subsection{Statistical Analysis of the Dataset}\label{subsec:stats} 
%\sysname consists of 86,978 video samples that span 500 ISL words. %, with multiple repetitions per word contributed by 15 native deaf signers. 
\changes{We collected 86,978 videos in total. 
We removed 72 of them before release because they were corrupted or did not have a human in them. 
The remaining 86,906 videos are available in the video package. 
%After removing defective samples, including zero-frame videos from the original 86,978 videos in \sysname, the cleaned dataset contains 86,794 valid video instances; removing an additional 24 videos\changes{, where participants pressed the start button, but did not perform a sign}, the final dataset contains 86,760 samples for downstream analysis. 
The dataset remains well-balanced across concepts, with an average of {173.81} samples per word (standard deviation: 4.34). }%\hey{fixing of numbers needed .... @nithin send this distribution asap}
%\nithin{Total 86978 videos we collected .In this  2 Files were corrupted. From remaining 86976 videos we removed 216 videos which has 100 percentage missing landmark (182 videos from round 1 of our data collection and 34 from round 2 -  "where participants pressed the start button, but did not perform a sign" was the example for the reason to get 100 \% missing landmark ). So that final dataset is 86978 - 2 - 216 = 86760. }

\begin{figure}[t]
    \centering
    \includegraphics[width=\textwidth]{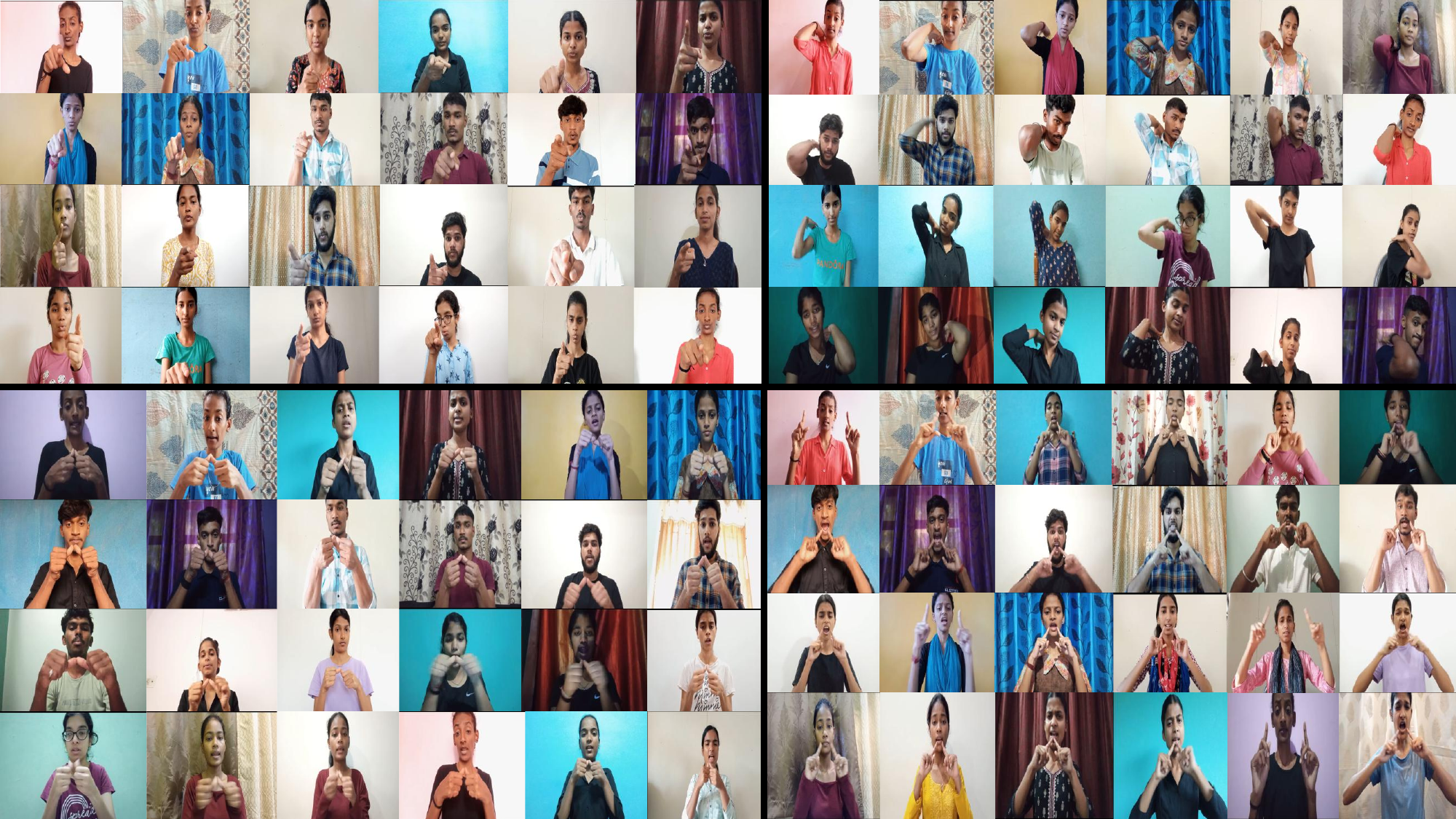}
    \caption{Example of some videos where the signers are signing the words ``You'', ``Back'', ``Absent'' and ``Loud''. From the thumbnails we observe that there is diversity in the signing styles, lighting conditions, and scene backgrounds.}
    \label{fig:datasetVariance}
\end{figure}

The videos were captured at 30 fps, resulting in a total of \changes{{11,872,120} decoded frames. 
%Video durations range from 0.27~seconds to 16.920~seconds, with an average duration of 4.614~seconds.
The average duration of a video in \sysname is 4.614 seconds. 
} 
We observed variability in signing duration across signers. 
The average video length across signers ranges from 3.505~seconds to 6.128~seconds, reflecting differences in signing speed and style. 
At word level, \textit{Campus} exhibits the longest average duration (9.410~seconds), while \textit{You} has the shortest (3.771~seconds). 
% During MediaPipe-based keypoint extraction, 24 additional videos were discarded, leaving 86,760 samples for downstream model training and evaluation. 
% In addition to temporal variation, the dataset captures diversity in real-world recording conditions, including differences in background, lighting, and participant appearance. 
Figure~\ref{fig:datasetVariance} presents thumbnails from four signs~(\textit{You}, \textit{Back}, \textit{Absent}, \textit{Loud}) in the dataset, \changes{illustrating the diversity in backgrounds, lighting, and signer appearance. }%demonstrating the variance in the collected data.

\subsection{Dataset Format and Contents}\label{subsec:datasetFormat}
% The \sysname dataset consists of RGB video recordings stored in MP4 format. 
% Videos are captured using the front-facing camera of a tablet device at a resolution of $1920 \times 1080$ pixels and 30 frames per second, and are encoded at a high bitrate ($\sim$30 Mbps) to preserve fine-grained hand articulation and minimize compression artifacts.

Each video corresponds to a single isolated sign and is associated with metadata including the signer identity, word label, and session information. 
The dataset is organized hierarchically by signer and then by word, enabling straightforward access to samples for each word and signer. 
%The filename is a timestamp when the file was recorded. 

\changes{
We release ISL-Connect as two separate packages. 
The video package contains the raw recordings in MP4 format, organized per-signer. 
The landmark package contains hand landmark files extracted using MediaPipe (HDF5 format) and MMPose (NumPy format), along with the CSV mapping files identifying train and test splits for signer-dependent training. 
Organization details of the dataset are presented in Appendix~\ref{sec:filestruct}. }

% In addition to the raw videos, we provide the hand landmark files extracted using both MediaPipe (HDF5 format) and MMPose (NumPy format), \changes{reducing the processing burden for researchers interested only in hand-based features. } % and are in (a) h5 format for Mediapipe (b) npy format for MMPose. The hand landmark files will help reduce the processing load in future experiments with this dataset, where researchers are interested only in hand-based gestures. 
% We have also included the CSV mapping files in the train and test datasets for the person dependent training. 

\changes{We consider raw video the primary, durable contribution of \sysname, since it does not depend on any particular processing pipeline. 
The landmark files are a convenient derivative tied to the MediaPipe and MMPose versions used at creation time.
As these tools evolve, the provided landmarks may not reflect newer outputs. 
}

\section{\changes{Baseline Architectures and Evaluation Setup}} \label{subsec:landmarkExtraction}
\begin{figure}[htbp]
    \centering
    \includegraphics[width=0.7\linewidth]{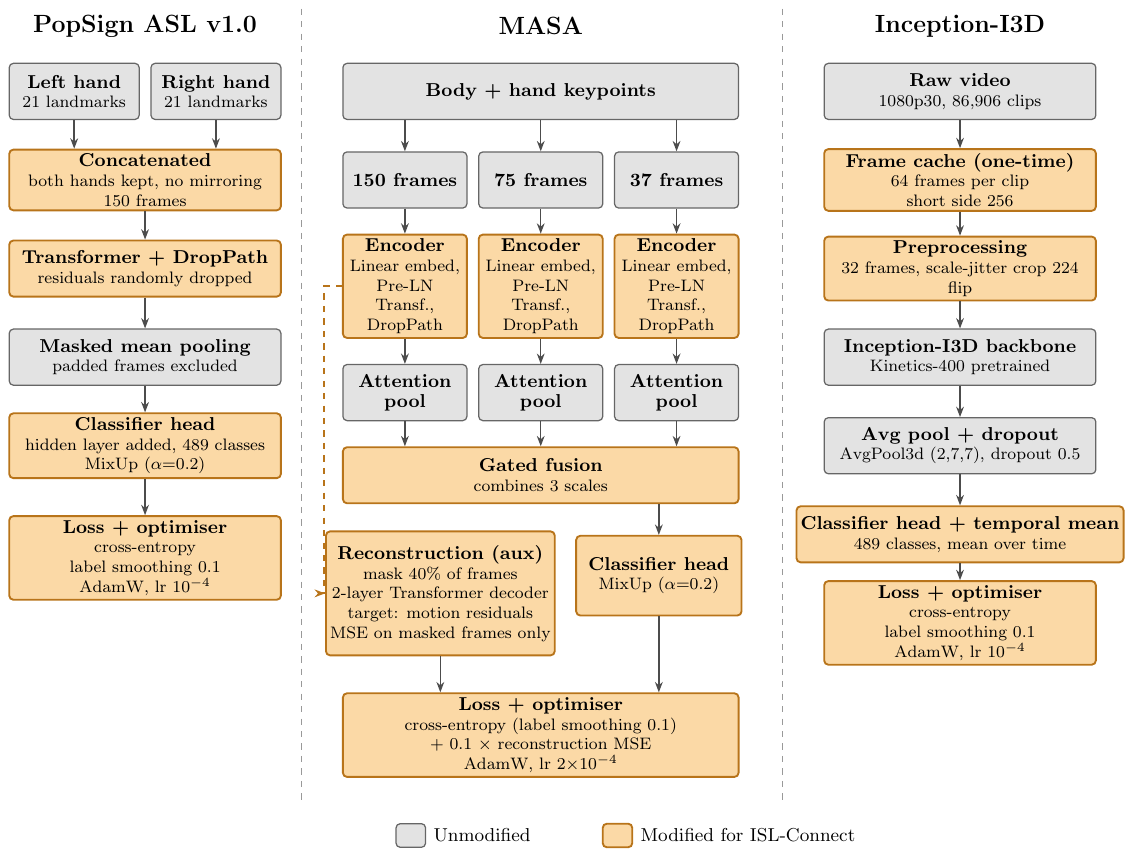}
    \caption{\changes{The three baseline pipelines: \popsign on hand landmarks, MASA on whole-body keypoints, and \ac{I3D} on RGB video. Orange modules are the ones we modified for \sysname. Grey modules are unchanged from the original pipelines.}} 
    %\hey{@Nithin: how does the figure mark the modules we modified (which color)?}\nithin{grey for unmodified , light orange for modified}
    \label{fig:architecture}
\end{figure}

\changes{We evaluate \sysname with three existing recognition pipelines, \popsign~\cite{popsign}, MASA~\cite{zhao2024masa}, and I3D~\cite{carreira2017quo}, which differ in their input representation: hand landmarks~(using MediaPipe~\cite{lugaresi2019mediapipe}), full-body landmarks~(using MMPose~\cite{mmpose2020}) and raw RGB video. 
A landmark is a body point, such as a fingertip, wrist or elbow, that a pose estimator locates frame by frame. 
Each landmark is stored as its image coordinates $(x,y)$ and one additional value.
MediaPipe adds a relative depth estimate $z$, and MMPose adds the detector's confidence~\cite{lugaresi2019mediapipe,mmpose2020}. 
%The hand pipeline adds a relative depth estimate $z$, and the full-body pipeline adds the detector's confidence.\sd{@Sudhamshu please check for correctness of the description especially $z$} 
We adapt each pipeline to two-handed \ac{ISL} signs and to the 489-class \sysname vocabulary.
Figure~\ref{fig:architecture} shows the three architectures and marks the modules we modified. 
Appendix~\ref{app:baselineDetails} provides the full adaptation, augmentation and training details. 
 }

% \hey{@Nithin, please fix in the figure source for camera-ready: (1) DropPath $\rightarrow$ stochastic depth (PopSign transformer, all three MASA encoders), (2) AvgPool3d(2,7,7) $\rightarrow$ average pooling, (3) Frame cache (one-time) $\rightarrow$ Frame subsampling, (4) optimiser $\rightarrow$ optimizer, (5) PopSign `no mirroring' reads as if we skip mirroring augmentation. I guess it means the hands are kept as recorded, so write `hands kept as recorded', (6) MASA `Body + hand keypoints' $\rightarrow$ `Whole-body keypoints' to match the text.}

\subsection{\changes{Baseline Architectures}}\label{subsec:modeltraining}
\changes{
%We select \popsign~\cite{popsign}, MASA~\cite{zhao2024masa}, and I3D~\cite{carreira2017quo} as the baseline architecture to evaluate \sysname on. 
The three pipelines, \popsign~\cite{popsign}, MASA~\cite{zhao2024masa}, and I3D~\cite{carreira2017quo}, cover the two dominant input choices in sign language recognition, i.e., landmarks~(\popsign and MASA) and pixels~(\ac{I3D}), and three temporal modeling strategies. 
Each landmark pipeline uses the extractor of its original model, i.e., MediaPipe for \popsign and MMPose for MASA. 
\popsign and MASA are trained from scratch, while \ac{I3D} is fine-tuned. 
%The complete training details and hyperparameter selection details can be found in Appendix~\ref{app:baselineDetails}. 
All three pipelines use the same train/test splits.
All three are trained with left-right mirroring, which swaps the signer's hands, because only one of the 15 signers is left-handed (Appendix~\ref{app:augmentation}).} %\hey{do we need to mention the 2 strategies -- 80:20 split and LOPO CV?}}\sd{The next section describes these details. adding here may make it redundant}

\noindpar{\changes{\popsign:}}
\changes{\popsign is a transformer encoder that models global temporal dependencies on per-frame hand landmarks extracted with MediaPipe Holistic~\cite{lugaresi2019mediapipe}. The original model takes a single hand. We feed both because \ac{ISL} signs are primarily two-handed. Each frame becomes one vector of the 42 landmarks plus one presence flag per hand. 
The sequences are fixed at 150 frames. Longer sequences are uniformly subsampled, and shorter sequences are zero-padded at the end.
We add stochastic depth~\cite{huang2016deep}, which skips residual blocks at random during training, to the encoder, and a hidden layer to the classification head (Appendix~\ref{subsec:archMod}).} 

% \hey{Should we mention temporal subsampling as 150 frames can also be obtained by chopping anything after 150 frames?}\sd{perhaps we should @Sudhamshu - what was the implementation here?}

% \hey{Is a 1 line about what has changed in the architecture needed here, so that it can support the figure. more details can be put in the appendix. Same comment for the next 2 pipelines also. Right now we dont have a reference to Appendix C}
%In the context of sign language recognition, landmarks are particularly effective as they capture the fine-grained articulations of the hands and the relative positioning of body parts that are essential for distinguishing between signs. 
% In this work, we extract landmark-based features using two pipelines: (i)~MediaPipe Holistic~\cite{lugaresi2019mediapipe} and (ii)~MMPose~\cite{mmpose2020}. % to obtain frame-wise keypoint representations, which are then used as input to the recognition models. 
% \changes{We use MediaPipe for hand-focused features and MMPose for full-body features specifically to match the input representations expected by our two evaluation pipelines, \popsign and MASA (Section~\ref{subsec:modeltraining}), respectively. 
% We refer readers to the original papers for their general architecture and keypoint schemes, and describe here only the choices specific to our adaptation for \sysname. }

\noindpar{\changes{MASA:}}
\changes{MASA operates on 133 whole-body keypoints extracted with MMPose~\cite{mmpose2020}, which includes both hands. It encodes the sequence at three temporal resolutions (150, 75, and 37 frames%\hey{again -- need to mention subsampled?}\sd{I think here it is clear as we are saying temporal resolution}
) with separate transformer encoders and fuses them through a learned gate. An auxiliary decoder reconstructs the motion residuals of masked frames, which regularizes the model towards temporal dynamics. A motion residual is the change in the keypoint positions between consecutive frames.
We add stochastic depth to the encoders and train the reconstruction jointly with the classifier. We drop the alignment of sign features with text semantics of the original MASA (Appendix~\ref{subsec:archMod}).
MASA complements \popsign by adding body and face context along with multi-scale temporal modeling.}

\noindpar{\changes{\ac{I3D}:}}
\changes{\ac{I3D} is a 3D convolutional network that operates on RGB clips with no landmark extraction. It is the RGB baseline of WLASL~\cite{Li2020WLASL}. We initialize the network from ImageNet and Kinetics~\cite{piergiaj-i3d} and fine-tune it end-to-end on 32-frame clips at $224 \times 224$ pixels. We replace the 400-class Kinetics head with a 489-class layer and average its predictions over time (Appendix~\ref{subsec:archMod}). \ac{I3D} tests whether a model without landmarks reaches the accuracy of landmark-based models on \sysname.}

% \changes{In addition to the two landmark-based representations, we evaluate a third pipeline operating directly on raw RGB video, without landmark extraction, using \ac{I3D}~\cite{carreira2017quo}. 
% Following the input convention established by WLASL~\cite{Li2020WLASL}, each video is sampled into a fixed-length clip of \hey{32} frames\hey{, about 7 frames per second on average for our 30 fps videos. Each frame is center-cropped to a square and resized to} \hey{$224 \times 224$} pixels.Pixel values are scaled to the range -1 to 1, as in WLASL, rather than normalized with ImageNet statistics.}
% \hey{@Nithin to check}\nithin{No sir, we used 32 frames instead of WLASL’s 64 frames. We reduced it to 32 frames mainly to reduce the increasing training time, since 32 frames is faster than 64 frames.}

%This representation uses spatiotemporal clips sampled from the raw video at a fixed resolution and frame count, as input to the \ac{I3D} architecture described in Section~\ref{subsec:modeltraining}.

\noindpar{\changes{Missing landmarks:}}
\changes{Landmark detection fails when a hand is occluded, blurred by motion or outside the frame.
In half of the videos, MediaPipe misses more than 10\% of the hand landmarks (Section~\ref{subsec:errorSourceAnalysis}). 
For both MediaPipe and MMPose pipelines, we replace missing landmarks with zeros and keep the frame. 
Keeping the frame preserves the temporal structure of the sign.
Replacing missing landmarks with zeros prevents NaN values from reaching the attention layers. 
Both pose estimators measure image coordinates from the top-left corner of the frame.
A zero-filled keypoint therefore lies at that corner.
We chose this corner to encode keypoints that lie outside the frame.
%In \popsign, a presense flag per hand also marks whether MediaPipe detected that hand. In MASA, a missing keypoint also has zero confidence. 
Of the 86,978 collected videos, we removed 72 before release as they were either corrupted or did not have a human in them. 
I3D uses raw video, so it uses all the remaining 86,906 videos. 
The two landmark extractors fail to detect landmarks in different videos; consequently, the corresponding pipelines use different subsets of the dataset. %so the two pipelines use different subsets.
MediaPipe detected no hand landmarks in any frame of 146 videos.
In 48 of these, the signer pressed start but did not sign.
In the other 98, the signer signed, but the hands were below the camera view, so the fingers were not visible (for example, in signs such as ``Belt'' and ``Monkey'').
The \popsign pipeline therefore uses the remaining 86,760 videos.
MMPose detected no landmarks in 38 videos, 28 of which have no signing.
MMPose estimates whole-body keypoints, so it still returns some keypoints for some videos in which MediaPipe finds no hand.
MASA therefore uses the remaining 86,868 videos. 
} 
\subsection{\changes{Evaluation Protocol}\label{subsec:evalCriteria}}
\noindpar{\changes{Data splits:}}
\changes{We evaluate every pipeline in two settings. The signer-independent setting uses \ac{LOSO} cross-validation and measures generalization to unseen signers. 
In each of the 15 folds, one signer is held out for testing and the model is trained on the other 14. The signer-dependent setting uses stratified 5-fold cross-validation, which gives five 80:20 train-test splits, and serves as a reference for signers seen in training. All experiments use isolated sign recognition over the 489-class label space (Section~\ref{subsec:vocab}) unless stated otherwise.}

\noindpar{\changes{Evaluation metrics:}}
\changes{Our primary metric is Top-1 accuracy, the percentage of test videos whose predicted label matches the ground truth. Top-5 accuracy counts a prediction as correct when the true label appears among the five highest-ranked classes. Top-5 accuracy matters for a 489-word vocabulary, in which several signs look alike. Macro-F1 averages the per-class F1 scores with equal weights per class. Weighted-F1 weights each class's F1 score by the number of the test videos in that class. For cross-validation experiments, we report the mean and standard deviation across folds. Each fold is a single training run with a fixed random seed.}

\section{Validation}\label{sec:validation}
% \sd{rename to Evaluation Protocol and organize as follows.:
% \subsection{Data Splits}
% write about LOSO and signer-dependent
% % \subsection{Metrics}
% % Top-1 accuracy, Top-5 accuracy and other metrics reported later
% }
%Now that we have described the data collected and the model trained, we next describe how we validated \sysname. 
\changes{We validate \sysname by benchmarking three recognition pipelines (\popsign, MASA, and I3D) under the protocol of Section~\ref{subsec:evalCriteria} and by analyzing where and why they fail.
We report several analyses.
Section~\ref{subsec:mainResult} measures recognition accuracy on unseen signers.
Sections~\ref{subsec:diffWords} and ~\ref{subsec:errorSourceAnalysis} separate classifier failures from landmark-extraction and capture failures.
Sections~\ref{subsec:trainingData} to ~\ref{subsec:framerate} vary the number of training videos per word, the number of training signers, the vocabulary size and the frame rate.
Below four training videos per word per signer, Top-1 accuracy falls faster. 
From eight to twelve training signers, Top-1 accuracy stays between 88.44\% and 89.64\% for \popsign and between 84.76\% and 85.94\% for MASA. 
%Beyond eight training signers, Top-1 accuracy changes by at most 1.20 percentage points.
At 5 fps, \popsign loses 3.56 percentage points of Top-1 accuracy.
Section~\ref{subsec:crossDataset} measures transfer in both directions between \sysname and two existing datasets, INCLUDE~\cite{include} and FDMSE-ISL~\cite{patra2024hierarchical}.
The error analyses and the cross-dataset evaluation use \popsign.
The analyses of training signers, vocabulary size and frame rate use the two landmark-based pipelines.}
\begin{table}[t]\changes{
    \centering
    \small
    \begin{tabular}{ccccc}
        \hline
        Setting & Metric & \popsign & MASA & \ac{I3D} \\
        \hline
        Signer-Independent (LOSO) & Top-1 Accuracy
            & 90.53\% $\pm$ 3.36 & 86.63\% $\pm$ 3.84 & {88.02\% $\pm$ 4.41} \\
        Signer-Independent (LOSO) & Top-5 Accuracy
            & 98.10\% $\pm$ 1.31 & 97.16\% $\pm$ 1.74 & {97.71\% $\pm$ 1.67} \\
        Signer-Independent (LOSO) & Macro F1
            & 89.66\% $\pm$ 3.76 & 85.73\% $\pm$ 4.23 & {87.25\% $\pm$ 4.65} \\
        Signer-Independent (LOSO) & Weighted F1
            & 89.80\% $\pm$ 3.66 & 85.88\% $\pm$ 4.14 & {87.38\% $\pm$ 4.54} \\
        \hline
        Signer-Dependent (5-fold) & Top-1 Accuracy
            & 94.84\% $\pm$ 0.23 & 93.20\% $\pm$ 0.69 & {94.82\% $\pm$ 0.20} \\
        Signer-Dependent (5-fold) & Top-5 Accuracy
            & 99.41\% $\pm$ 0.07 & 99.16\% $\pm$ 0.17 & {99.46\% $\pm$ 0.06} \\
        Signer-Dependent (5-fold) & Macro F1
            & 94.71\% $\pm$ 0.22 & 93.09\% $\pm$ 0.71 & {94.75\% $\pm$ 0.19} \\
        Signer-Dependent (5-fold) & Weighted F1
            & 94.77\% $\pm$ 0.23 & 93.16\% $\pm$ 0.71 & {94.80\% $\pm$ 0.20} \\
        \hline
    \end{tabular}
    \caption{Recognition performance of \popsign, MASA and \ac{I3D} under signer-independent (\ac{LOSO}) and signer-dependent (5-fold, 80:20 split) cross-validation. Values are mean $\pm$ standard deviation across folds.}
    \label{tab:generalResult}}
\end{table}

%\subsection{Results and Data Validation}

%\hey{\url{https://docs.google.com/document/d/1i3iJtVXJL6GETS5nh7Zh8eV2cQVynQqvVGep0BUOoVs/edit?usp=sharing}-Results}
%\sd{perhaps rename this to Results and Dataset Validation}

\subsection{Generalization Across Signers}\label{subsec:mainResult}
%Performance Analysis of Signer-independent cross-validation-30fps. 
% We evaluated the recognition performance under both signer-independent and signer-dependent settings to assess the ability of models to generalize across users. 
% In the signer-independent setting, we adopt a \ac{LOSO} cross-validation protocol across the 489 classes. 
% By utilizing a subject-disjoint approach, where each fold reserves one user entirely for testing while training on the remaining 14, we aimed to measure the system’s true generalization to unseen signers. 
% As a reference, we additionally report performance under a signer-dependent setting using a stratified 5-fold cross validation over all samples. 

%Throughout the 15 folds, the optimization process was stable; training Top-1 accuracy converged to 95.75\% $\pm$ 0.16\%, while Top-5 accuracy reached 99.70\% $\pm$ 0.02\% \hey{What does this mean? And is this for PopSign or MASA???}. 
%This consistency across folds suggests that the underlying sign representations are effectively learnable and that the model is resilient to variations in training subject partitions. 
\changes{Accuracy for all three pipelines drops for unseen signers (Table~\ref{tab:generalResult}). 
From the signer-dependent to the \ac{LOSO} setting, Top-1 accuracy drops by 4.31 percentage points for \popsign, 6.57 for MASA and 6.80 for \ac{I3D}.}

\changes{Under \ac{LOSO}, \popsign has the highest Top-1 accuracy (90.53\% $\pm$ 3.36), followed by \ac{I3D} ({88.02\% $\pm$ 4.41}) and MASA (86.63\% $\pm$ 3.84). RGB-based \ac{I3D} comes within {2.51} percentage points of the landmark-based \popsign, less than either pipeline's standard deviation across folds. Under \ac{LOSO}, Top-5 accuracy is 98.10\% for \popsign, {97.71\%} for \ac{I3D} and 97.16\% for MASA. For \popsign, the true label appears among the five highest-ranked classes in about 80\% of the videos misclassified under Top-1 evaluation. In the signer-dependent setting, Top-5 accuracy is above 99.1\% for all three pipelines.} 

% \changes{Table~\ref{tab:generalResult} reports recognition performance for all three pipelines. }
% We observe a consistent drop in performance under the signer-independent \ac{LOSO} setting compared to the signer-dependent setting for all models. 
% \changes{Under \ac{LOSO}, } \popsign achieves the highest Top-1 accuracy (90.53\% $\pm$ 3.36\%)\changes{, followed by I3D (89.06\% $\pm$ 4.33\%) and MASA (86.63\% ± 3.84\%). 
% The gap between \popsign and I3D is smaller than the standard deviation during the \ac{LOSO} cross-validation. 
% This demonstrates that a model operating directly on raw RGB video can perform on par with landmark-based models on \sysname. 
% The models are closer still in Top-5 accuracy, where \popsign achieves 98.10\% $\pm$ 1.31\%, I3D 97.86\% $\pm$ 1.72\%, and MASA 97.16\% ± 1.74\%. 
% When the correct sign is not the top prediction, it is almost always among the five highest-ranked classes, which is relevant in a large vocabulary where several signs can look alike. }
%\hey{@Nithin, can you provide the range of error, i.e., the person with the worst accuracy number, what was the value, and for the best accuracy number, what was the value. Report only for \popsign}
% \nithin{For PopSign ASL v1.0, the best Top-1 accuracy is 94.40\% for USER006, while the worst is 83.42\% for USER013. For Top-5 accuracy, the best performance is 99.53\% for USER001, while the worst is 95.45\% for USER005.}

\changes{Accuracy varies across held-out signers. For \popsign, per-signer Top-1 accuracy ranges from 83.42\% to 94.40\%, and Top-5 accuracy ranges from 95.45\% to 99.53\%. For \ac{I3D}, per-signer Top-1 accuracy ranges from 76.08\% to 93.06\% and Top-5 accuracy ranges from 93.36\% to 99.27\%. For MASA, per-signer Top-1 accuracy ranges from 77.42\% to 91.16\% and Top-5 accuracy ranges from 93.41\% to 98.94\%. 
The one left-handed signer reaches 88.32\% Top-1 accuracy with \popsign, within the 83.42\% to 94.40\% range of the right-handed signers. %\hey{compare with the range of the 14 right-handed signers before claiming that handedness has no effect}\nithin{compared with all 14 signers , it comes 10 th in top 1 accuracy comparing to other signers, and 9 th in top 5 accuracy comparing with all other signers }. 
Section~\ref{subsec:diffWords} identifies the words that cause the most errors.}

\subsection{\changes{Per-Word Error Analysis}}\label{subsec:diffWords}
\begin{figure}[t]
    \centering
        \begin{subfigure}[b]{0.48\textwidth}
        \centering
        \includegraphics[width=\textwidth]{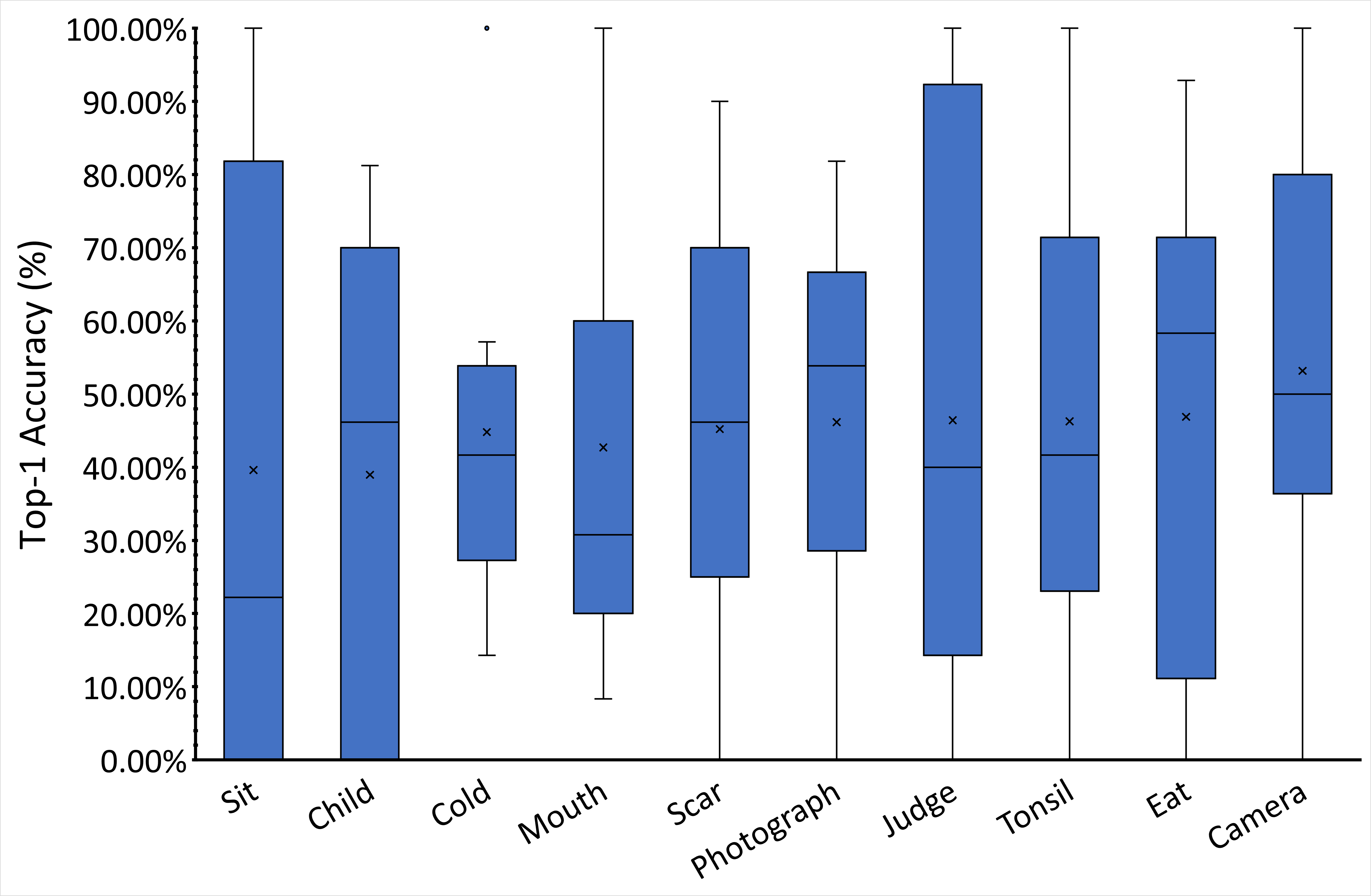}
        \caption{Box-plot presenting the fold-wise Top-1 accuracy for the 10 words with lowest Top-1 accuracies. }
        \label{subfig:foldwise}
    \end{subfigure}
    \hfill
    \begin{subfigure}[b]{0.48\textwidth}
        \centering
        \includegraphics[width=\textwidth]{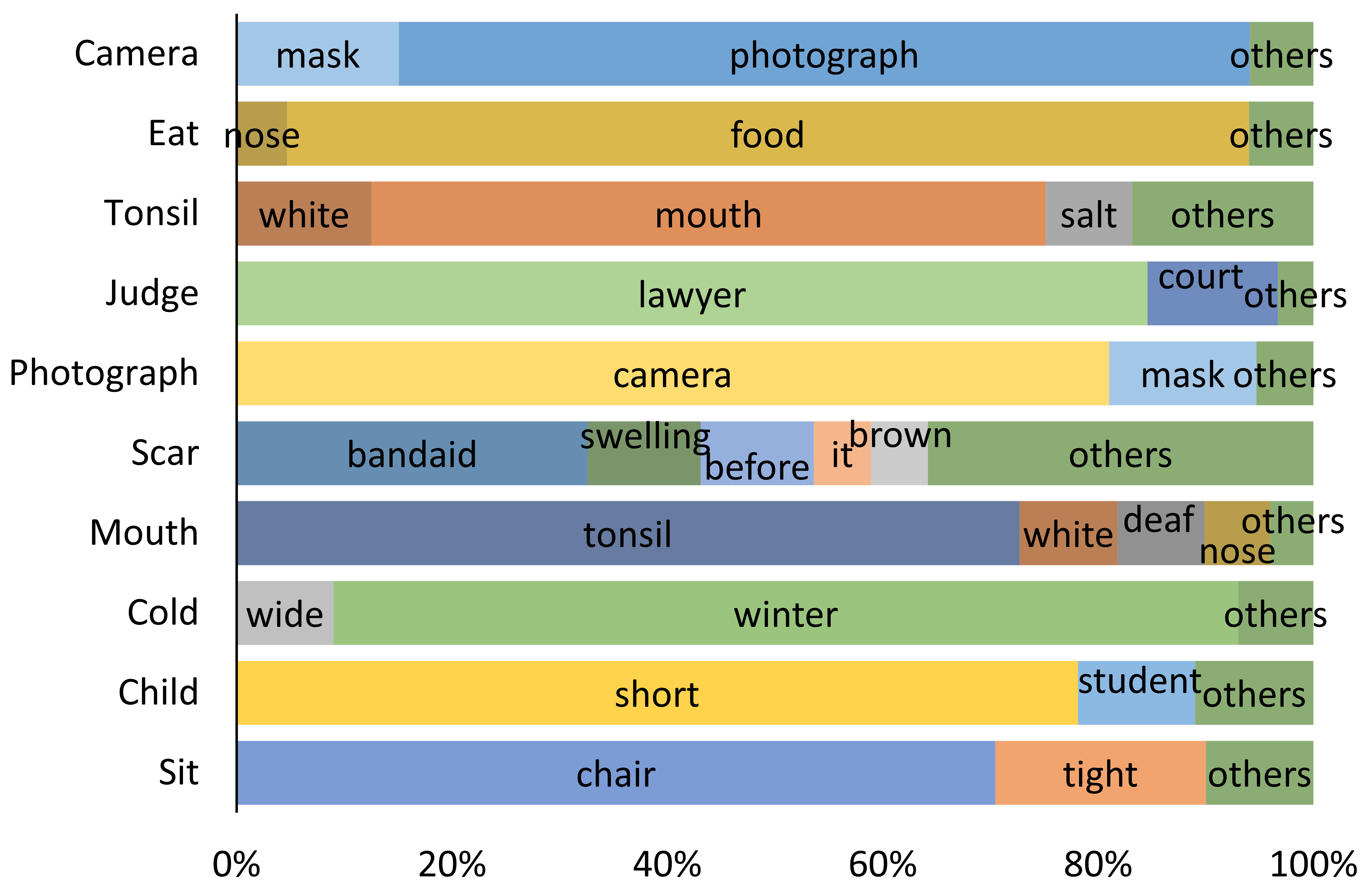}
        \caption{Commonly misclassified class for the 10 words with the lowest accuracies.}
        \label{subfig:tough}
    \end{subfigure}
    \caption{\changes{Words with the lowest Top-1 accuracy for \popsign under \ac{LOSO}.}}
    \label{fig:toughWords}
\end{figure}

\changes{We compute per-word accuracy from the \popsign \ac{LOSO} predictions, pooled over the 15 folds.  
For 10 of the 489 words, we observed Top-1 accuracy between 41.0\% and 51.7\% against a mean of 90.5\% over all words (Figure~\ref{subfig:foldwise}). 
For these ten words, accuracy ranges from 0\% for some held-out signers to 100\% for others. 
Each signer contributes about 12 videos per word, so per-signer accuracy of one word moves in steps of about 8 percentage points.}

% \changes{Average accuracy can hide difficult signs, so we examine accuracy for each of the 489 classes. 
% This analysis uses the \popsign \ac{LOSO} results, pooled over all 15 folds. 
% Figure~\ref{subfig:foldwise} presents 10 words with the lowest pooled Top-1 accuracy, which ranges from 41.0\% to 51.7\%, compared with a mean of 90.5\% across all words. 
% Accuracy for these words also varies widely across held-out signers, from 0\% for some signers to 100\% for others. 
% Each signer contributes only about 12 videos per word, so accuracy per word and signer is coarse.
% }

\changes{For nine of the ten words, most errors are confusions with one other sign. The most frequent incorrect prediction accounts for 62\% to 90\% of the errors for each of these words (Figure~\ref{subfig:tough}). ``Sit'' is predicted as ``chair'' in 71\% of its errors, ``child'' as ``short'' in 78\%, ``tonsil'' as ``mouth'' in 62\%, and ``eat'' as ``food'' in 90\%. The signs in each pair look similar. ``Scar'' is the exception: its errors spread over 30 classes, and its most frequent wrong prediction, ``bandaid'', accounts for 33\%. 
We merged ``Byte'' and ``Bite'' because signers signed them identically (Section~\ref{subsec:vocab}). 
The pairs above have distinct reference signs, so we keep them as separate classes. 
}

\begin{figure*}[t]
  \centering
  \begin{minipage}[b]{0.33\textwidth}
    \centering
    \includegraphics[width=\linewidth]{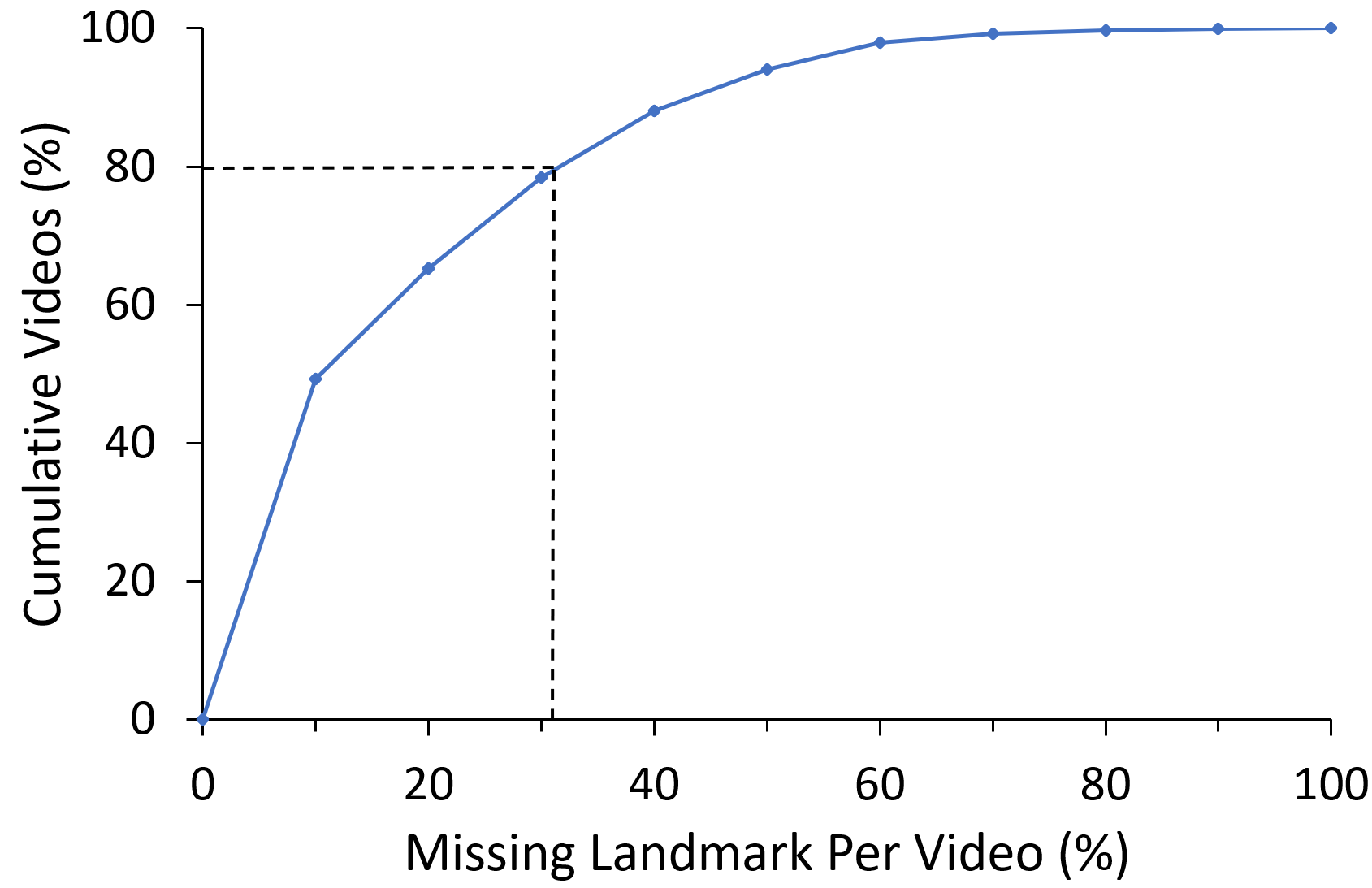}
    \captionof{figure}{\changes{Cumulative distribution of missing landmarks per video.}}
    \label{fig:cdf}
  \end{minipage}
  \hfill
  \begin{minipage}[b]{0.62\textwidth}
    \centering
\changes{    \begin{tabular}{ccc}
        Primary cause of error	& Videos	&Share\\\hline
         Confusion between visually similar signs & 213 & 53.25\% \\
         Mis-prediction with no identifiable cause & 110 & 27.50\%\\
         Signer performed a different sign & 43 & 10.75\%\\
         Landmark-extraction failure & 25 & 6.25\%\\
         Capture-level issue & 9 & 2.25\%\\
         \hline
         {Total}&{400}&{100\%}\\\hline
    \end{tabular}
}
    \captionof{table}{\changes{Primary cause of error in a manual audit of 400 videos that \popsign misclassified under \ac{LOSO}.}}
    \label{tab:misclassifiedVideos}
  \end{minipage}
\end{figure*}

\subsection{\changes{Error Source Analysis}}\label{subsec:errorSourceAnalysis}
\changes{
Accuracy alone does not identify the source of an error, i.e., whether it arises from image capture or from classifier failure. 
We analyze the errors of \popsign under \ac{LOSO}, since it depends most directly on landmark quality.
We use two analyses. 
The first relates errors to missing landmarks. 
The second is a manual audit of 400 errors. 
% In a manual audit of 400 errors that \popsign makes under \ac{LOSO}, 213 (53.25\%) are confusions between visually similar signs, as in Section~\ref{subsec:diffWords}. Landmark-extraction failures and capture-level issues together cause 34 (8.5\%). We analyze \popsign because it depends most directly on landmark quality. A second analysis relates its error rate to the fraction of missing landmarks. 
}

% \changes{Accuracy alone does not show whether errors come from the capture, from landmark extraction, or from the classifier. 
% We examine this for \popsign under \ac{LOSO}, since it is the pipeline most directly dependent on landmark quality, using two complementary analyses.}

\noindpar{\changes{Landmark missing-data rate: }} \changes{
When MediaPipe does not detect a landmark, we replace its values with zeros (Section~\ref{subsec:modeltraining}). 
We count a landmark as missing in a frame when all three of its coordinates are zero.
For each video, we add up the missing landmarks over all frames.
We divide this by $21 \times$ the number of frames for a one-handed sign, and by $42 \times$ the number of frames for a two-handed sign.
This gives the percentage of missing landmarks per video. 
Figure~\ref{fig:cdf} shows the cumulative distribution of the percentage of missing landmarks per video over the 86,760 videos. 
49.3\% of the videos have at most 10\% missing, and 80.0\% have at most 32\%. 
Only 228 videos (0.3\%) have more than 80\% missing. 
For every bin (0-10\%, 10-20\%, ... 90-100\% missing landmarks) we computed the percentage of misclassified videos and observed that the error rate is between 5.5\% and 10.5\% for videos with up to 90\% missing landmarks, and 21.9\% for videos above 90\% missing landmarks (77 videos). 
Errors therefore rise only when almost all landmarks are missing, which affects very few videos.
%We exclude the 216 videos in which MediaPipe detected no hand in any frame.
}

\noindpar{\changes{Manual audit:}} \changes{
Two researchers independently classified 400 misclassified videos sampled using stratification by signer into five categories. 
% The categories are capture-level issue (\texttt{CAP}), misprediction with no identifiable cause (\texttt{MOD}), landmark-extraction failure (\texttt{LEF}), signer performed a different sign (\texttt{SIG}), and confusion between visually similar signs (\texttt{GEN}).
% \sd{are we using these codes anywhere? If not, can we replace with below sentence?}
Each video was assigned to: confusion between visually similar signs, misprediction with no identifiable cause, a different sign performed by the signer, landmark-extraction failure, and capture-level issue.}

\changes{
We first report inter-rater reliability.
Raw observed agreement was 62.00\% ($P_o = 0.620$, 248 of 400 classifications).
The categories are unordered, so we used unweighted Cohen's Kappa ($\kappa$) and Gwet's Agreement Coefficient~1 ($\mathrm{AC}_1$). 
Cohen's Kappa indicated moderate agreement ($\kappa = 0.434$, $\mathrm{SE} = 0.027$, 95\% CI $[0.380,\, 0.488]$, $p < .001$). 
Confusion between visually similar signs accounted for more than half of the ratings, resulting in skewed marginal distributions. 
We therefore also report $\mathrm{AC}_1$, which yielded a chance-corrected agreement of $0.548$ ($P_e = 0.159$).
The two researchers resolved all 152 discrepancies through structured discussion, with no deadlock that needed a third party. 
}

\changes{Table~\ref{tab:misclassifiedVideos} shows the consensus causes. 
213 errors (53.25\%) are confusions between visually similar signs, as in Section~\ref{subsec:diffWords}. 
110 (27.50\%) had no identifiable cause, although they might be attributable to classifier confusion. 
43 (10.75\%) occurred when the signer performed a different sign. 
Landmark-extraction failures and capture-level issues together account for 34 errors (8.5\%).
Most errors with an identifiable cause are therefore confusions between similar signs, not missing landmarks.
% \\
% \\XXXXXXXXXXXXXXXXXXXX\\\\
% Two authors manually reviewed 400 videos that \popsign misclassified under \ac{LOSO}, sampled with stratification by signer. 
% The 400 videos are 5.1\% of the 7,853 misclassified videos. The annotators applied the following checks in order and assigned the first that matched:(1)~the target and predicted signs are visually similar; (2)~the signer performed a different sign from the one prompted\hey{confirm the position of this check in the order}; (3)~the hands are missing, out of frame or poorly tracked; (4)~the recording has a problem such as poor framing or low video quality. Errors that matched none of the checks were labeled misprediction with no identifiable cause. The two annotators resolved disagreements by discussion. Each video receives the first matching cause, so the share of landmark-extraction failure and capture-level issues are lower bounds. Table~\ref{tab:misclassifiedVideos} reports the share of each clause.
}

\begin{figure*}[t]
  \centering
  \begin{minipage}[t]{0.48\textwidth}
    \centering
    \includegraphics[width=0.9\linewidth] {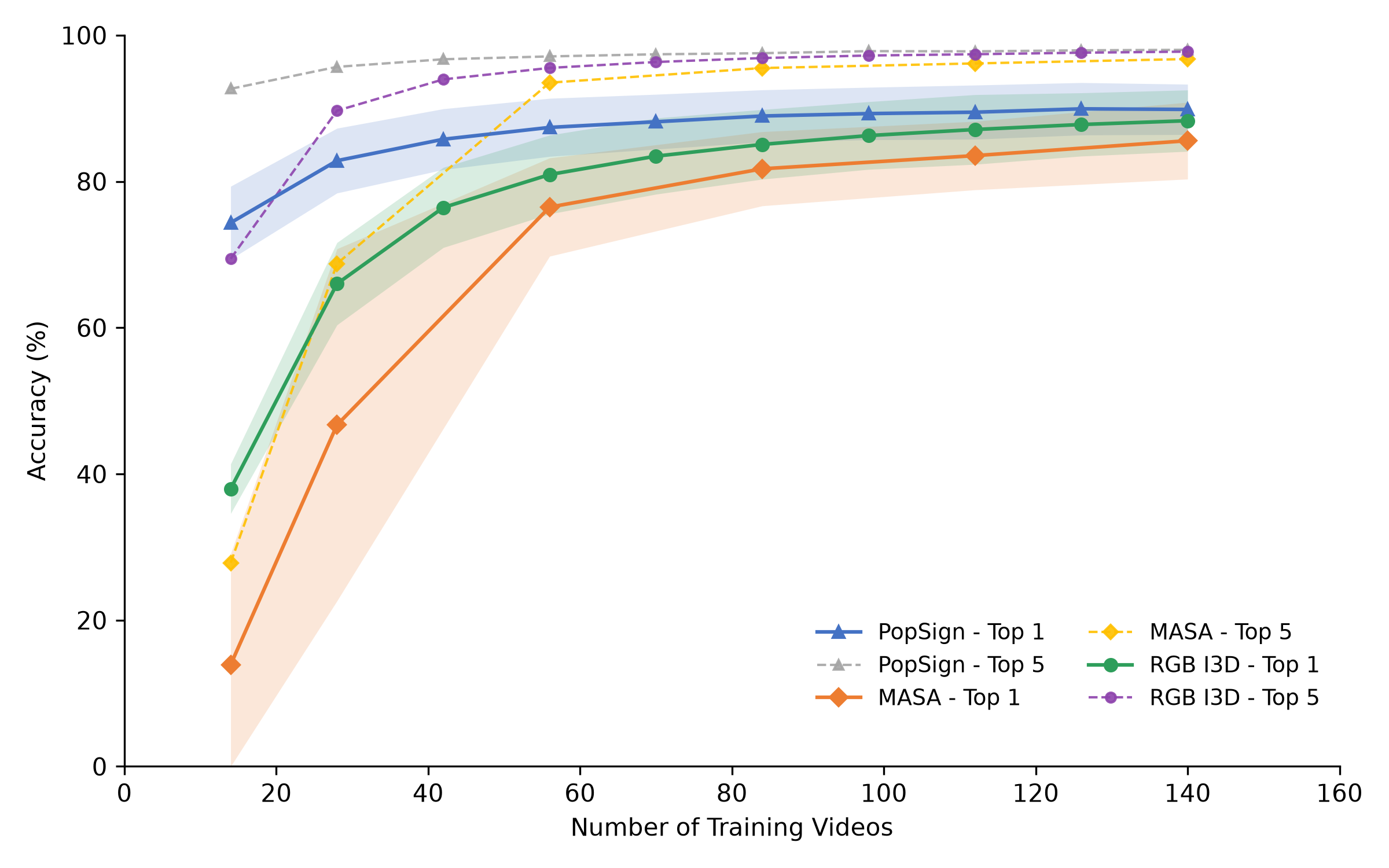}
    \caption{\changes{Top-1 and Top-5 accuracy under \ac{LOSO} against the number of training videos per word per signer ($n$), for \popsign, MASA and \ac{I3D}.}
    }
    \label{fig:vidacc}
  \end{minipage}
  \hfill
  \begin{minipage}[t]{0.48\textwidth}
    \centering
    \includegraphics[width=0.9\linewidth]{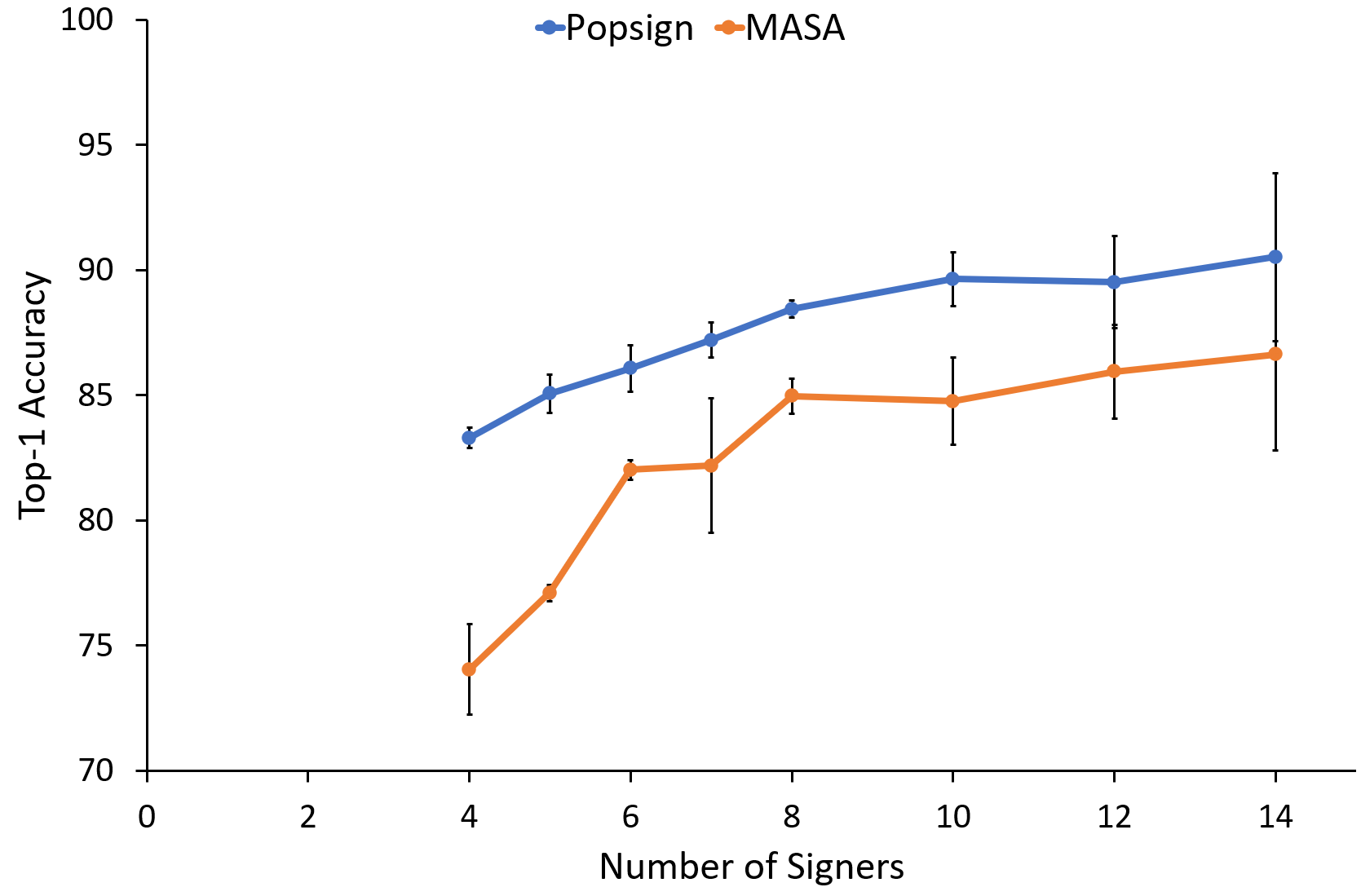}
    \caption{\changes{Effect of reducing the number of signers for training the model and comparing the performance with a left-out signer.}}
    \label{fig:reducingSigners}
  \end{minipage}
\end{figure*}

\subsection{Impact of Training Data Availability}\label{subsec:trainingData}
\changes{
All three pipelines lose Top-1 accuracy under LOSO as the number of training videos per word decreases, with a faster decline below four videos per word per signer.  
\popsign loses the least: from ten to four videos per word per signer, its Top-1 accuracy drops by 2.46 percentage points, against 7.16 for \ac{I3D} and 9.08 for MASA. We use at most $n$ videos per word from each of the 14 training signers, so the training set has at most $14n$ videos per word. A signer with fewer than $n$ videos of a word contributes all of them. We test on all videos of the held-out signer, for $n$ from 10 down to 1. Figure~\ref{fig:vidacc} plots Top-1 and Top-5 accuracies against $n$.}

\changes{For \popsign, Top-1 accuracy is 89.85\% at $n = 10$ (about 134 videos per word) and 89.47\% at $n = 8$. 
It declines to 88.16\% at $n = 5$ (at most 70 videos per word), 87.39\% at $n = 4$ (56 videos per word), and 85.77\% at $n = 3$ (42 videos per word). It then falls to 82.84\% at $n = 2$ (28 videos per word) and 74.35\% at $n = 1$ (14 videos per word). 
Top-5 accuracy and macro-F1 follow the same trend. 
\ac{I3D} reaches 88.31\% Top-1 accuracy at $n = 10$, 87.10\% at $n = 8$, 80.94\% at $n = 4$ and 66.00\% at $n = 2$.
MASA reaches 85.57\% Top-1 accuracy at $n = 10$, 83.53\% at $n = 8$, 76.49\% at $n = 4$, and 46.70\% at $n = 2$.
At $n=2$, the standard deviation across folds is 4.43 percentage points for \popsign and 24.08 for MASA. Three of the 15 folds account for most of MASA's standard deviation. On these three folds, \popsign's Top-1 accuracy stays within one standard deviation of its mean.}
% \hey{@Nithin (camera-ready) confirm that \popsign is within one SD of its mean on those three folds, (2) give the MASA Top-1 accuracy on those folds and which signers they hold out.}
% \nithin{standard deviations of \popsign at n= 2 is  4.43 and MASA at n=2 is 24.08 (because in three fold top1 test result is too low , but popsign those folds work fine though) }

\changes{INCLUDE~\cite{include} has 17 videos per word and FDMSE-ISL~\cite{patra2024hierarchical} has 20. On \sysname, this number of videos lies between $n=1$ (14 videos per word, 74.35\% Top-1 accuracy for \popsign) and $n=2$ (28 videos per word, 82.84\%).}

\subsection{\changes{Impact of Number of Training Signers}}\label{subsec:numberofsigners}
%\hey{IS this needed?}
\changes{Top-1 accuracy on unseen signers rises with the number of training signers up to eight and levels off beyond. 
{We train on $k = \{4, 5, 6, 7, 8, 10, 12\}$ signers and test on the remaining unseen signers for each $k$. %, using three predefined signer splits for each $k$. 
}
We run this experiment for \popsign and MASA (Figure~\ref{fig:reducingSigners}).  
Top-1 accuracy rises with $k$ up to eight signers for both models.
\popsign goes from 83.30\% at four signers to 88.44\% at eight, and MASA from 74.05\% to 84.98\%.
From eight to twelve signers, \popsign stays between 88.44\% and 89.64\%, and MASA between 84.76\% and 85.94\%. 
%These changes beyond eight signers are about the size of the standard deviations. \hey{@Nithin SD should be stated to make such statement}\nithin{I have added SD in imwut works ppt for all number of signers }
Top-5 accuracy is above 91\% for both models even with four signers.
At twelve signers, both models are close to their 14-signer \ac{LOSO} accuracy of 90.53\% and 86.63\%. 
MASA is more sensitive to the number of signers than \popsign. 
Each additional signer also contributes training videos, so this experiment measures the joint effect of signer count and data volume. 
}

\subsection{Impact of Vocabulary Size}\label{subsec:vocabSize}
\changes{
Recognition is easier with fewer classes.
We test this by shrinking the vocabulary from 489 words to about 100 words.
We split the 489 classes into five disjoint random subsets of about 100 words each.
For each subset, we run a full \ac{LOSO} evaluation over the 15 signers on that subset's classes.
We repeat this with five random partitions, which gives 25 subset evaluations.
We run this analysis for the two landmark-based pipelines only. 
}

\changes{
On the full vocabulary, \popsign reaches 90.53\% Top-1 accuracy and MASA reaches 86.63\%.
On the 100-word subsets, \popsign reaches 94.97\% and MASA reaches 92.07\%.
Top-5 accuracy shows the same pattern. 
The choice of words matters less than the vocabulary size.
For \popsign, Top-1 accuracy across the 25 subsets ranges from 92.79\% to 96.50\%.
The mean of each partition ranges from 94.77\% to 95.07\%.
All of these exceed the 90.53\% on the full vocabulary.
For MASA, Top-1 accuracy across the 25 subsets ranges from 89.73\% to 94.31\%, with the lower end above the 86.63\% on the full vocabulary.  
}

\changes{
The standard deviation on the 100-word subsets is 0.12 for \popsign and 0.16 for MASA, computed over the five partition means.
The full-vocabulary standard deviations, 3.36 for \popsign and 3.84 for MASA, are computed over the 15 held-out signers.}

\subsection{Impact of Frame Rate}\label{subsec:framerate}
%An extremely interesting experiment from mobile computing point of view is deploying models on the mobile devices. 

\changes{
On a tablet, the \popsign pipeline takes about 200 ms to process one frame, so it sustains at most 5 fps, compared with the 30 fps frame rate of our recordings.
We test whether accuracy holds at 5 fps.
We subsample each video temporally from 30 fps to 5 fps and then repeat the \ac{LOSO} evaluation.
We run this analysis for the two landmark-based pipelines.}

\changes{
At 5 fps, \popsign reaches 86.97\% Top-1 accuracy, 3.56 percentage points below its 90.53\% at 30 fps.
Its Top-5 accuracy is 97.07\% (98.10\% at 30 fps), macro-F1 is 85.80\%, and weighted-F1 is 86.02\%.
MASA reaches 70.31\% Top-1 accuracy at 5 fps, 16.32 percentage points below its 86.63\% at 30 fps.
Its Top-5 accuracy is 90.58\% (97.16\% at 30 fps), macro-F1 is 68.77\%, and weighted-F1 is 68.94\%.
The two pipelines differ in both input keypoints and temporal modeling; either difference can cause the gap.}

\begin{table}[t]
    \centering
\changes{    \begin{tabular}{cccccc}
         Train $\rightarrow$ Test & Classes & Top-1 & Top-5 & Macro-F1 & Weighted-F1 \\\hline
         \sysname $\rightarrow$ INCLUDE & 195 (shared) & 29.03\% & 50.73\% & 27.15\% & 27.71\% \\
         \sysname $\rightarrow$ INCLUDE & 78 (matched) & 62.89\% & 83.14\% & 60.44\% & 60.03\% \\
         \sysname $\rightarrow$ FDMSE-ISL & 380 (shared) & 36.45\% & 55.78\% & 33.16\% & 33.16\% \\
         \sysname $\rightarrow$ FDMSE-ISL & 136 (matched) & 72.87\% & 93.31\% & 71.72\% & 71.72\% \\\hline
         INCLUDE $\rightarrow$ \sysname & {195} (shared) & 21.40\% & 42.75\% & 18.33\% & 18.56\% \\
         INCLUDE $\rightarrow$ \sysname & {78} (matched) & 35.03\% & 65.52\% & 37.34\% & 39.01\% \\
         FDMSE-ISL $\rightarrow$ \sysname & 380 (shared) & 13.09\% & 29.63\% & 11.51\% & 11.36\% \\
         FDMSE-ISL $\rightarrow$ \sysname & 136 (matched) & 28.38\% & 54.73\% & 25.42\% & 25.65\% \\\hline
    \end{tabular}
    \caption{Cross-dataset performance of \popsign. Shared: all classes in both vocabularies. Matched: shared classes that an ISL interpreter confirmed are signed the same way in both datasets. With FDMSE-ISL as the test set, macro-F1 equals weighted-F1 because every class has the same number of videos.}
    \label{tab:crossdataset}
}
\end{table}

\subsection{\changes{Cross-dataset Evaluation}}\label{subsec:crossDataset}
\changes{
We test transfer between \sysname and two existing ISL datasets, INCLUDE~\cite{include} and FDMSE-ISL~\cite{patra2024hierarchical}, in both directions using \popsign. 
For each pair of datasets, we use two sets of classes. 
Shared classes are the classes present in both vocabularies.
There are 195 for INCLUDE (39.9\% of the 489 words) and 380 for FDMSE-ISL (77.7\%).
Matched classes are the shared classes that an ISL interpreter confirmed are signed the same way in both datasets. 
There are 78 for INCLUDE and 136 for FDMSE-ISL.
% \hey{(2) `39\% of the 500 words'. I think \sysname has 489 classes so $193/489 = 39.5\%$, $380/489 = 77.7\%$ should be used}\nithin{edited the paragraph with 489 words count} 
INCLUDE and FDMSE-ISL were recorded in a different region of India than the ISLRTC videos, so some shared words are signed differently.}

\changes{
Table~\ref{tab:crossdataset} presents the results of training \popsign on one dataset and testing on a different dataset. 
From the table we observe that a model trained on \sysname reaches 29.03\% Top-1 accuracy on the shared classes of INCLUDE and 36.45\% on those of FDMSE-ISL.
On the matched classes, it reaches 62.89\% and 72.87\%. 
In the other direction, a model trained on INCLUDE reaches 21.40\% on the shared classes of \sysname and 35.03\% on the matched classes.
A model trained on FDMSE-ISL reaches 13.09\% and 28.38\%.
INCLUDE and FDMSE-ISL have 17 and 20 videos per word, against more than 170 for \sysname. 
Evaluation in the reverse direction therefore combines domain shift with the effects of a smaller training set. 
%The reverse direction therefore combines the domain shift with a smaller training set. 
}

\changes{
The capture conditions of the datasets differ.
INCLUDE and FDMSE-ISL were recorded in studios with fixed cameras, and \sysname on tablets in free-living conditions.
The camera position, sensor resolution, and signer-to-camera distance differ.
Landmarks extracted from INCLUDE are closer together than those from \sysname, which is consistent with signers recorded from farther away or at a different scale.
We therefore normalize the landmark scale of each hand in both datasets before evaluation.
We center each hand on its wrist and divide its 21 landmarks by a reference length.
The reference length is the median distance between the wrist and the base of the middle finger over the frames in which the hand is detected.
Scale normalization raises the Top-1 accuracy of the model trained on \sysname on INCLUDE from about 7\% to 29\% on the shared classes and to 63\% on the matched classes.
On the matched classes, Top-1 accuracy (62.89\% and 72.87\%) is below the \ac{LOSO} accuracy on \sysname (90.53\%), but Top-5 accuracy reaches 83.14\% and 93.31\%.
In most cases, a list of five candidates therefore contains the correct sign, which suffices for applications where the user confirms the sign. }
\section{Discussion}\label{sec:discuss}

\sysname can support the development of assistive communication tools\changes{, educational applications for learning and teaching ISL, and broader accessible human-computer interaction research for underrepresented sign languages.} 
% that improve accessibility for the deaf and hard-of-hearing community. 
% It can also enable educational applications for learning and teaching \ac{ISL}, particularly for children and non-native users. 
% Importantly, such tools can assist hearing parents of deaf children in learning sign language, helping to bridge early communication gaps within families. 
% More broadly, this work contributes to inclusive human-computer interaction by facilitating the design of scalable and accessible sign language systems. 
In this section we discuss some possible applications of this dataset. 
\changes{\sysname enables these applications; it does not evaluate them. 
Our experiments (Section~\ref{sec:validation}) benchmark isolated-sign recognition, not a learning application, a parent user, or real-time interaction. 
We treat the applications below as directions the dataset supports, each to be evaluated in its own right in future work.}

\subsection{Application and Future Work}\label{subsec:appFuture}
\begin{figure}[t]
    \centering
    \includegraphics[width=0.4\linewidth]{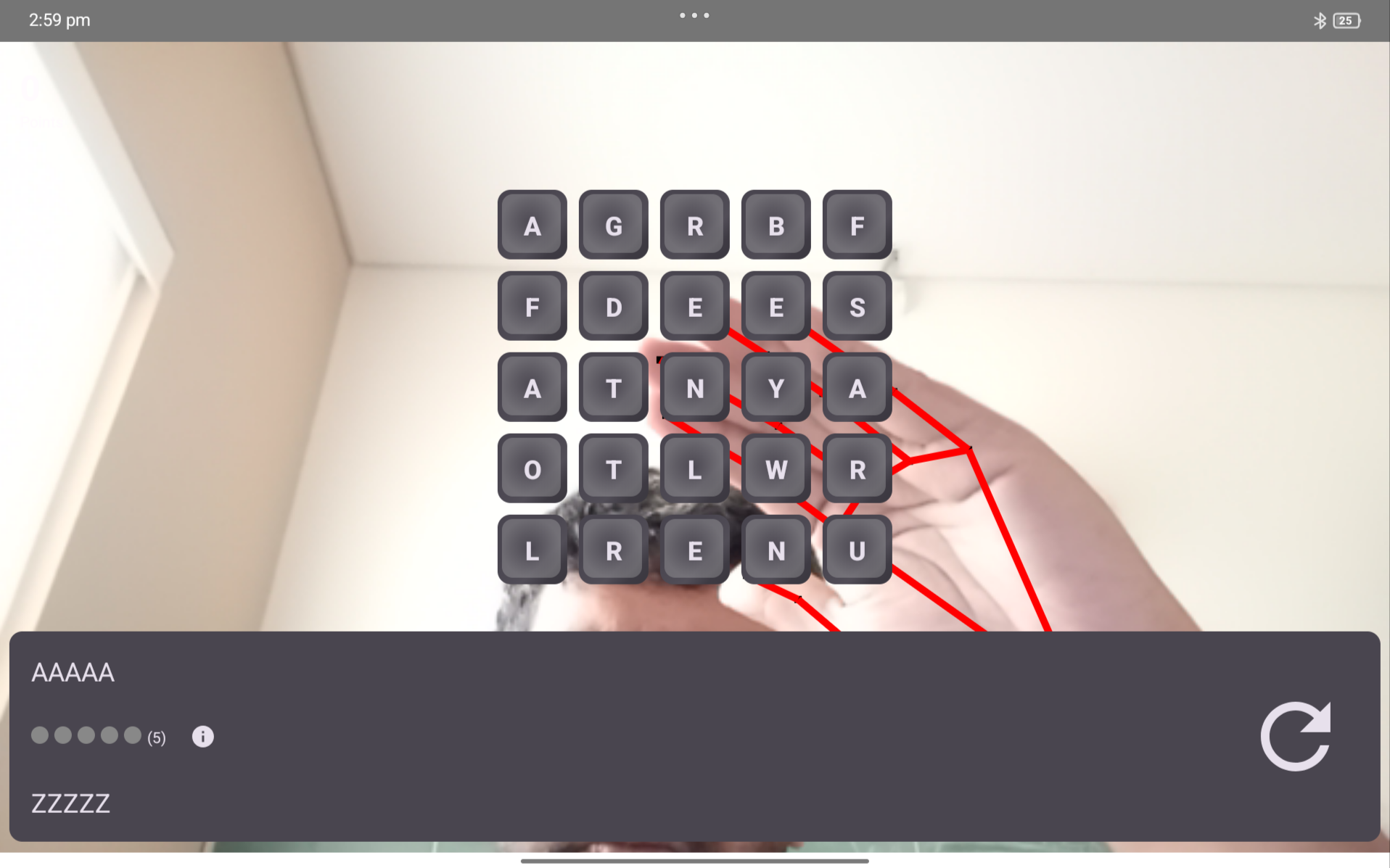}
    \caption{Screenshot of the Boggle-like game that we are developing for teaching \ac{ISL} to hearing parents of deaf children, and new deaf signers who are not exposed to \ac{ISL}. }
    \label{fig:boggle}
\end{figure}

\noindpar{Developing games for mobile devices: }
We are in discussions with a local Deaf school about games to help parents or new students learn \ac{ISL}. 
The school's headmaster noted a communication gap between parents and children, and that new students often arrive with limited vocabulary.
%Any game that will help parents learn sign language will be helpful. 
%Additionally, the headmaster mentioned that new joiners to the school usually arrive with very little vocabulary. 
%Anything that can engage the new students in school will be helpful too. 
We have been working with the PopSign team to port their game for \ac{ISL}, and the school has shown interest in the same. 
Additionally, we are working towards developing a Boggle-like game that allows identifying words in a word-grid. 
The Boggle-like game currently runs on an Android tablet and can detect and process landmarks and execute the machine learning pipeline. 
A screenshot of the game is shown in Figure~\ref{fig:boggle}. 
As a next step, we plan to share the game with families through schools and localize it into the state's language. %will work with some of the schools in the region and share the game with the families to explore. 
%Additionally, we will work on converting the game so that it works in the local language of the state. 

\noindpar{Optimizing Performance: } 
We will focus on optimizing models for real-time inference on resource-constrained devices such as tablets and smartphones. 
To optimize performance, we will explore improving temporal downsampling strategies, introducing lightweight architectures, and developing more efficient on-device inference pipelines to balance system-level trade-offs between latency, energy consumption, and recognition accuracy~\cite{chu2011balancing}. 
We will also investigate adaptive processing approaches that dynamically adjust frame rates based on input complexity to further improve deployment efficiency. 
Our frame-rate experiments already demonstrate the feasibility of this approach for at least one of our baselines.  
Such systems can support applications such as \ac{ISL}-learning games, real-time sign-to-speech translation, and the generation of IMU datasets~\cite{Santhalingam2023Synthetic, Kwon2020imutube}.
Specifically, with the IMU datasets, we can develop future ubiquitous systems that can detect signs using wearable devices such as smartrings and smartwatches and provide real-time translations. 

\noindpar{Storytelling Applications: }
% An interesting direction for future work is the use of such systems for storytelling applications, particularly for children learning \ac{ISL}. 
% Interactive systems could generate or interpret sign language narratives to support early education and engagement. 
% However, this requires moving beyond isolated word recognition to sentence-level and continuous sign understanding, where temporal structure, grammar, and context play a critical role. 
% Extending the dataset to include sentence-level annotations would therefore be essential to enable such applications.
% We aim to explore storytelling applications using such systems, particularly for children learning \ac{ISL}. 
% We aim to develop interactive systems that generate and interpret sign language narratives to support early education and engagement. 
\changes{We aim to explore interactive systems that generate and interpret sign language narratives for children learning ISL. }
To enable this, we must move beyond isolated word recognition and address sentence-level and continuous sign understanding, where temporal structure, grammar, and context play a critical role. 
There has been some work in continuous sign recognition in \ac{ISL}~\cite{joshi2024isign}. 
However, no existing \ac{ISL} dataset contains multiple repetitions of the same sentences. 
We plan to extend the dataset to include sentence-level annotations to support these applications.

% \noindpar{Broader Impact: } 
% \sysname has the potential to support the development of assistive communication tools that improve accessibility for the deaf and hard-of-hearing community. 
% It can also enable educational applications for learning and teaching \ac{ISL}, particularly for children and non-native users. 
% Importantly, such tools can assist hearing parents of deaf children in learning sign language, helping to bridge early communication gaps within families. 
% More broadly, this work contributes to inclusive human-computer interaction by facilitating the design of scalable and accessible sign language systems. 

\subsection{Limitations}\label{subsec:limitation}

\noindpar{\changes{Population diversity: }} 
\changes{
\sysname's 15 signers were recruited from a single regional center.
We designed the dataset's free-living capture to reflect real-world environments and signing behavior, not to sample the full dialectal and regional range of ISL (Section~\ref{subsec:designdecisions}).
Our cross-dataset evaluation (Section~\ref{subsec:crossDataset}) shows how much signing varies across sources.
An ISL interpreter confirmed that only 78 of the 195 words shared with INCLUDE and 136 of the 380 words shared with FDMSE-ISL are signed the same way as in \sysname.
On these confirmed words, a model trained only on \sysname reaches 62.89\% and 72.87\% Top-1 accuracy, and 83.14\% and 93.31\% Top-5 accuracy, on INCLUDE and FDMSE-ISL.
We see extending \sysname to signers from additional regions as a natural next step.  
}

\noindpar{\changes{Prompted Signing: }} \changes{In our data collection, signers watched the \ac{ISLRTC} reference videos while signing.
This fixes the lexical choice for each concept. 
Execution, including timing, articulation, and non-manual behavior, however, still varies naturally across repetitions and signers (Section~\ref{subsec:designdecisions}). 
A fixed reference sign also keeps repetitions of a word concentrated on one variant, rather than split across whatever variants signers might otherwise choose, which supports the repetition counts central to this dataset. 
\sysname therefore captures how a given sign is performed, not which sign a signer would choose spontaneously. 
Elicitation methods that relax this constraint are a promising direction for future \ac{ISL} datasets.
}

\noindpar{Capturing Dialect: } 
The current dataset was created using the \ac{ISLRTC} reference vocabulary, which provides a standardized representation of \ac{ISL}. 
However, \ac{ISL} exhibits regional and dialectal variations across different parts of India, which are not fully captured in this dataset. 
As a result, models trained on this data may implicitly learn a canonical form of signing and may not generalize well to dialectal variants encountered in real-world settings. 
This raises an important challenge for cross-dialect generalization, where a model trained on one variant of a sign must correctly recognize alternate forms used in different regions. 
Future work could explore transfer learning and domain adaptation approaches, where models trained on a standardized dataset are adapted to new dialects with limited additional data, or evaluated in a cross-dialect setting to better understand generalization gaps.
% The current dataset is created using the \ac{ISLRTC} reference videos. 
% There are multiple variants of \ac{ISL} in India. 
% \ac{ISLRTC} has helped develop the initial dictionary for \ac{ISL}. 

% \noindpar{Number of Signers: } 
% Our dataset includes recordings from 15 Deaf signers, which is larger than many existing \ac{ISL} datasets but still limited relative to the diversity of the signing population. 
% While our results demonstrate reasonable generalization across these participants, the variability observed in signer-independent evaluation suggests that increasing the number of signers could further improve robustness. 
% Expanding the dataset to include a larger and more diverse participant pool, including variations in age, region, and signing experience, would enable a more comprehensive evaluation of model generalization. 

\noindpar{Prompts and Isolated Words: } 
Although the data was collected in free-living environments, the use of prompt-driven recording introduces a level of structure that differs from natural, unprompted signing. 
The prompts are necessary for establishing ground truth in the dataset, and are commonly used in many isolated-word dataset collections. 
As a result of the prompt-driven approach, the dataset may not fully capture the distribution of natural, unprompted signing behavior. 
Furthermore, the dataset is limited to isolated word-level signing and does not capture continuous or sentence-level communication.  
The absence of continuous sentences limits the ability to study temporal dependencies and grammatical structure inherent in natural sign language use.
However, our current goal is to teach isolated words to new signers, and the approach suits that objective.

\section{Conclusion}\label{sec:conclusion}
This paper  presents \sysname, a real-world dataset with over 86,000 videos for \ac{ISL} recognition collected from 15 Deaf signers in unconstrained environments using a mobile tablet device. 
Unlike prior datasets that rely on controlled settings or limited vocabularies, \sysname captures signing variations across 500 words, multiple repetitions, and diverse recording conditions, making it a realistic benchmark for developing robust sign language recognition systems in the future.

We describe the dataset's design, data collection pipeline, and processing steps, and provide detailed statistics and a standardized format to support reuse. 
\changes{We validated \sysname with three recognition pipelines, \popsign, MASA, and an I3D-based RGB baseline, over 489 classes. 
All three achieved strong recognition performance. 
Under \ac{LOSO} evaluation, they reach 90.53\%, 86.63\%, and 88.02\% Top-1 accuracy. 
Our analysis also exposed concrete challenges, including signer-independent generalization, data efficiency, vocabulary scaling, temporal resolution, and transfer to other \ac{ISL} datasets. 
On words signed the same way, a model trained on \sysname reaches 83.14\% and 93.31\% Top-5 accuracy on INCLUDE and FDMSE-ISL. 
}
%Through validation with both PopSign and MASA, we showed that \sysname enables strong recognition performance while exposing challenges in signer-independent generalization, data efficiency, vocabulary scaling, and temporal resolution. 
%These findings emphasize the importance of large-scale, diverse datasets for advancing practical sign language recognition systems and illustrate the trade-offs involved in deploying such systems on resource-constrained devices.
These results show why large-scale, diverse datasets matter for practical sign language recognition, and they show the trade-offs involved in deploying such systems on resource-constrained devices. 

Overall, \sysname provides a comprehensive and challenging benchmark for ISL recognition. %, bridging the gap between controlled dataset collection and real-world deployment. 
\changes{We acknowledge that it is not a representative sample of \ac{ISL} signing across India's regions and dialects. } 
We designed it to bridge controlled dataset collection and real-world deployment. 
We believe that this dataset will support future research in inclusive communication technologies and help develop robust \ac{ISL} systems. 
\section{Dataset and Code Availability} \label{sec:codeAvailability}
All code and software developed by our lab for this project is publicly available. 
However, for software from other institutions that we used in this project, we can assist in connecting with the appropriate research teams, which can share the software under their applicable licenses. 
The current dataset, comprising 86,906 videos, occupies 1.51~TB.
Furthermore, the extracted landmark data and other metadata are approximately 22~GB. 
% Due to current upload constraints, for the review process, 
We have uploaded the videos and landmarks in HuggingFace which can be accessed through the URL {\url{https://huggingface.co/spaces/bsenselab/ISL-Connect-DataCard}}. 
The repository contains all the necessary landmark files to execute the model. 
Additionally, we have uploaded all the necessary code to GitHub, where it can be accessed at \url{https://github.com/ISL-data/ISL_ML_Models}. 
In the future, the dataset will also be maintained in our institutional repository under CC-BY 4.0 license and will be available to anyone. 
\bibliographystyle{ACM-Reference-Format}
\bibliography{ref}
\appendix
\section{List of Words Used in the Dataset}\label{sec:LoW}
In this section, we list the words used in the dataset. The words fall into 17 categories, as indicated in Section~\ref{sec:datasetdes}. These categories are: `Actions \& Verbs', `Animals', `Body, Health \& Personal Care', `Clothing \& Accessories', `Colours \& Visual Attributes', `General Adjectives \& Qualities', `Emotions \& Mental States', `Education, Communication \& Language', `Food \& Drink', `Home \& Household Items', `People, Family \& Social Roles', `Society, Law, Money \& Public Life', `Nature \& Environment', `Places \& Transport', `Sports, Games \& Recreation', `Technology, Media \& Tools', `Time, Function Words \& General Concepts'. Although we have not classified the concepts based on these categories, future researchers may choose to do so. 

{\footnotesize
\setlength{\tabcolsep}{4pt}
\renewcommand{\arraystretch}{1.08}

\begin{longtable}{>{\raggedright\arraybackslash\bfseries}p{2.9cm} >{\raggedright\arraybackslash}p{9.6cm} >{\raggedleft\arraybackslash}p{0.9cm}}
\caption{Semantic categorization of the vocabulary dataset. Spellings are preserved as they appear in the ISLRTC source material.}
\label{tab:datasetWordsRevised17Final} \\
\toprule
\textsc{Category} & \textsc{Words} & \textsc{Count} \\
\midrule
\endfirsthead

\multicolumn{3}{c}{{\footnotesize\textit{Table \thetable{} continued}}} \\
\toprule
\textsc{Category} & \textsc{Words} & \textsc{Count} \\
\midrule
\endhead

\midrule
\endfoot

\bottomrule
\endlastfoot

Actions \& Verbs
& Accept, Adopt, Approve, Beat, Become, Bite, Blow, Call, Catch, Change, Clarify, Clean, Close, Cook, Cry, Dance, Dash, Eat, Enter, Fall, Feel, Find, Finish, Get, Give, Go, Hang, Have, Help, Hit, Join, Justify, Knock, Marry, Open, Packing, Paint, Peel, Plan, Rush, Shoot, Sit, Stay, Support, Swim, Touch, Wait, Walk, Work, Wash face, Wash hands, Travel
& 52 \\

Animals
& Animals, Ant, Bear, Birds, Calf, Cat, Cow, Deer, Dog, Donkey, Duck, Eagle, Elephant, Fish, Fox, Giraffe, Horse, Lion, Monkey, Mouse, Owl, Sheep, Snake, Spider, Squirrel, Tortoise, Wolf, Zebra
& 28 \\

Body, Health \& Personal Care
& Anxiety, Bald, Band-aid, Brain, Breathe, Cure, Deaf, Energy, Exercise, Fat, Head, Health, Hearing, Heart, Liver, Medicine, Mouth, Nose, Pain, Panic, Scar, Swelling, Tear, Thin, Thirsty, Tonsil, Comb, Soap, Toothbrush, Toothpaste
& 30 \\

Clothing \& Accessories
& Belt, Bib, Button, Coat, Dress, Glove, Gloves, Hat, Mask, Shirt, Sweater, Zipper, Badge, Earrings, Jewelery, Necklace, Ring
& 17 \\

Colours \& Visual Attributes
& Black, Blue, Bright, Brown, Colour, Dark, Green, Grey, Pink, Rainbow, Red, White
& 12 \\

General Adjectives \& Qualities
& Absent, Alive, Bad, Beautiful, Better, Big, Careful, Cheap, Cold, Cool, Cute, Dry, Easy, Expensive, Famous, Fast, Favourite, Fine, Funny, Good, Hard, Heavy, Hot, Large, Little, Loud, Low, Mean, Narrow, New, Old, Quiet, Ready, Rich, Poor, Same, Short, Slow, Small, Square, Tall, Tight, Ugly, Warm, Weak, Wet, Wide
& 47 \\

Emotions \& Mental States
& Fear, Happy, Jealous, Nice, Regret, Sad, Shy, Upset, Dream, Daydream
& 10 \\

Education, Communication \& Language
& Book, Chart, Concept, Education, Letter, Paper, Pen, Photograph, Picture, Vocabulary, Good afternoon, Good evening, Good morning, Good night, Hello, No, Please, Thank you, Yes
& 19 \\

Food \& Drink
& Beetroot, Biscuit, Bread, Candy, Drink, Food, Mango, Oil, Onion, Papaya, Pineapple, Pizza, Potato, Pumpkin, Salt, Samosa, Sandwich, Soup, Syrup, Tea, Tomato, Water, Watermelon, Lunch
& 24 \\

Home \& Household Items
& Bath, Bathroom, Bowl, Candle, Chair, Clock, Cupboard, Door, Gate, Glass, House, Kitchen, Lamp, Light, Lock, Mat, Mug, Sink, Sofa, Spoon, Toothpick, Window
& 22 \\

People, Family \& Social Roles
& Adult, Aunt, Baby, Boy, Child, Daughter, Family, Father, Female, Friend, Girl, God, Grandfather, Grandmother, Husband, Kid, King, Lady, Man, Mother, Myself, Neighbor, Queen, Sister, Son, Uncle, Wife, Woman, Young, Younger, Younger-sister, Actor, Artist, Author, Doctor, Editor, Job, Judge, Lawyer, Manager, Newsreader, Official, Plumber, Police, President, Secretary, Student, Teacher, Waiter
& 49 \\

Society, Law, Money \& Public Life
& Bail, Ban, Election, Handcuffs, Kidnap, Proof, Quota, Thief, Wanted, War, Bill, Coin, Discount, Income, Offer, Price, Accident, Meeting, Party, Shooting, Gift, Flag, Gun
& 23 \\

Nature \& Environment
& Beach, Cave, Earthquake, East, Eco, Fire, Flower, Garden, Hill, Lightning, Monsoon, Moon, Rain, Rose, Sea, Season, Slope, Snow, Spring, Summer, Sun, Universe, Waterfall, Winter
& 24 \\

Places \& Transport
& Airport, Bank, Campus, Capital, City, Court, Factory, Farm, India, Jail, Library, Location, Market, Office, Restaurant, Road, School, Shop, Temple, Town, University, Zoo, Aeroplane, Boat, Bullock cart, Bus, Car, Cycle, Motor, Parachute, Transport, Truck, Van, Vehicle
& 34 \\

Sports, Games \& Recreation
& Ball, Baseball, Basketball, Football, Game, Golf, Sports, Team, Ballet, Hide-and-seek, Kite
& 11 \\

Technology, Media \& Tools
& Byte, Calculator, Camera, Computer, Google, Laptop, Radio, Technology, Telescope, Television, Movie, Music, Bag, Balloon, Basket, Bell, Bolt, Cage, Cloth, Fan, Hammer, Handle, Key, Knife, Ladder, Paperclip, Pin, Scissors, Tape, Tool
& 30 \\

Time, Function Words \& General Concepts
& Age, Birthday, Century, Date, Day, Deadline, Evening, Holiday, Hour, Monday, Month, Morning, Night, Noon, Once, Saturday, Soon, Sunday, Thursday, Time, Today, Tomorrow, Tonight, Tuesday, Wednesday, Weekly, Year, Yesterday, After, All, Alot, Any, Back, Before, Behind, Few, Half, He, Her, His, I, It, Next, Our, Over, She, Some, That, They, This, Under, Up, We, What, Where, Which, Why, You, Your, Yourself, Way, Mass, Noise, Pair, Range, Rank, Waste, Things
& 68 \\

\midrule
\textbf{Total} & & \textbf{500} \\
\end{longtable}
}

In addition to these words, we identified synonyms and homonyms in the dataset, which we grouped as follows: 
\begin{enumerate}
    \item Lady, Female, Woman $\Rightarrow$ Woman
    \item Next, After $\Rightarrow$ Next
    \item Over, Finish $\Rightarrow$ Finish
    \item Few, Some $\Rightarrow$ Few
    \item Big, Large, A lot $\Rightarrow$ Large
    \item It, This, That $\Rightarrow$ It
\end{enumerate}

There was one singular, plural pair, `Glove' and `Gloves', for which we retained the concept `Gloves'. 
Finally, students interpreted `Byte' as a typographical error for `Bite' and signed accordingly.

\newpage
\section{Dataset and File Structure}\label{sec:filestruct}
The current folder structure of the dataset uploaded to HuggingFace is as follows:

\changes{\textbf{Video Package}}

-- Video package root --

\hspace{0.3in}|-- User001

\hspace{0.6in}|-- <word>\_<sessionId>\_<clipId>.mp4

\hspace{0.3in}|-- User002

\hspace{0.3in} $\cdots$

\hspace{0.3in}|-- User015

\changes{\textbf{Landmark Package}}

-- Landmark package root --

\hspace{0.3in}|-- MediaPipe

\hspace{0.6in}|-- User001

\hspace{0.9in}|-- <word>\_<sessionId>\_<clipId>.h5

\hspace{0.3in}|-- MediaPipe

\hspace{0.6in}|-- User002

\hspace{0.6in} $\cdots$

\hspace{0.6in}|-- User015

\hspace{0.3in}|-- Pose

\hspace{0.6in}|-- User001

\hspace{0.9in}|-- <word>\_<sessionId>\_<clipId>.npy

\hspace{0.6in}|-- User002

\hspace{0.6in} $\cdots$

\hspace{0.6in}|-- User015

\hspace{0.3in}|-- MappingFiles

\hspace{0.6in}|-- PersonDependentTrain.csv

\hspace{0.6in}|-- PersonDependentTest.csv

% -- dataset root --

% \hspace{0.3in}|-- Videos

% \hspace{0.6in}|-- User001

% \hspace{0.9in}|-- <word>\_<sessionId>\_<clipId>.mp4

% \hspace{0.6in}|-- User002

% \hspace{0.6in} $\cdots$

% \hspace{0.6in}|-- User015

% \hspace{0.3in}|-- Landmarks

% \hspace{0.6in}|-- MediaPipe

% \hspace{0.9in}|-- User001

% \hspace{1.2in}|-- <word>\_<sessionId>\_<clipId>.h5

% \hspace{0.9in}|-- User002

% \hspace{0.9in} $\cdots$

% \hspace{0.9in}|-- User015

% \hspace{0.6in}|-- Pose

% \hspace{0.9in}|-- User001

% \hspace{1.2in}|-- <word>\_<sessionId>\_<clipId>.npy

% \hspace{0.9in}|-- User002

% \hspace{0.9in} $\cdots$

% \hspace{0.9in}|-- User015

% \hspace{0.3in}|-- MappingFiles

% \hspace{0.6in}|-- PersonDependentTrain.csv

% \hspace{0.6in}|-- PersonDependentTest.csv

Here 

<word> is one of the 500 words from the dataset, 

<sessionId> is a unique identifier for the 15-minute session, 

<clipId> is the unique identifier of the clip in the session. 

%This dataset does not have the complete video data due to size constraints. 
% The complete video dataset is not included in this upload due to size constraints. 
% However, anyone can use the Landmark files to reproduce the results. 
% In the future, we will host the entire dataset using our institute's repository. 
\newpage
\section{\changes{Baseline Implementation Details}}\label{app:baselineDetails}
\changes{This appendix describes the details of the input representations, architectural changes, augmentations and training hyperparameters for the three baselines in Section~\ref{subsec:modeltraining}}. 

\subsection{\changes{Input Representations}}\label{app.featureRep}
\noindpar{\changes{MediaPipe~(\popsign):}}
\changes{From MediaPipe Holistic~\cite{lugaresi2019mediapipe}, we keep the 21 landmarks of each hand as $(x,y,z)$ triples, where $z$ is the relative depth estimate. Each frame becomes a 128-dimensional vector: the $2 \times 21 \times 3 = 126$ hand coordinates plus one presence flag per hand, which marks whether MediaPipe detected that hand. Longer sequences are uniformly subsampled to 150 frames, and shorter sequences are zero-padded at the end.}
% \hey{@Nithin (1) Please confirm that $z$ is MediaPipe's relative depth estimate (Section~\ref{subsec:landmarkExtraction}) currently says only `plus extra values'. (2) Sequences shorter than 150 frames: are zeros padded at the end, as Section~\ref{subsec:modeltraining} says?}\nithin{(1)yes confirmed . (2) zero padded at the end , true .}

\noindpar{\changes{MMPose~(MASA):}}
\changes{From MMPose whole-body estimation~\cite{mmpose2020}, we keep the signer with the largest bounding box. We store all 133 keypoints, including 21 per hand, as $(x, y, \text{confidence})$, giving a tensor of shape $(T, 133, 3)$. The first temporal scale pads or center-crops the sequence to 150 frames. Uniform subsampling with strides 2 and 4 gives the 75-frame and 37-frame scales. }
% \hey{@Nithin (camera-ready) (1) MASA center-crops sequences longer than 150 frames, which drops the start and end of the sign, while \popsign subsamples them uniformly. Is that correct and why the difference? (2) Are the strides 2 and 4 applied to the 150-frame sequence? $150/4 = 37.5$, is the third scale 37 or 38 frames? }

\noindpar{\changes{RGB (\ac{I3D}):}}
\changes{We first subsample each video uniformly to 64 frames at a short side of 256 pixels. From these 64 frames, the model receives 32 evenly spaced frames that span the whole video. The mean video duration is 4.61~s, so the 32 frames correspond to about 7 frames per second. WLASL~\cite{Li2020WLASL} uses 64 frames; we feed 32 to reduce training time. Each frame is center-cropped to a square and resized to $224 \times 224$ pixels. Pixel values are scaled to $[-1,1]$ as done in WLASL.}
% \hey{@Nithin (1) this paragraph says 32 frames are sampled from each video, but the \ac{I3D} training paragraph says 64 frames are cached and 32 are sampled from the cache. Which is it, and whih 32 of the 64 are used at test time? (2) 'About 7 frames per second' assumes an average video length of about 4.5~s. What is the mean video duration?}
% \nithin{We uniformly sample 64 frames from each video and cache them at 456 × 256 (H.264, CRF 20). From the cache we feed 32 frames to I3D: at test time, 32 evenly spaced frames spanning the whole clip; in training, the same grid with random jitter of about ±1 cached frame. For a mean video duration of D seconds this is about 32/D frames per second (about 7 fps for D = 4.57 s)}

\changes{We do not apply frame rate normalization because all videos are recorded at 30~fps. We extract landmarks once, offline, and reuse them across experiments.}

\subsection{\changes{Architectural Modifications}}\label{subsec:archMod}
\noindpar{\changes{\popsign:}}
\changes{We keep both hands as recorded and concatenate them, with their presence flags, into one 128-dimensional vector per frame before the Transformer encoder. We add layer-wise stochastic depth~\cite{huang2016deep} to the encoder. Stochastic depth skips each residual block at random during training and keeps all blocks at test time. Following the linear decay rule of Huang et al.~\cite{huang2016deep}, the skip probability rises linearly with depth to 0.1 in the last of the four encoder layers. We add a hidden layer of width 128 to the classification head which predicts 489 classes. The backbone and temporal modeling are otherwise unchanged.}
% \hey{@Nithin (1) concatenate the left and right hand channels: does each frame become one 126-dimensional vector ($2 \times 21 \times 3$), or do the hands stay as separate channels as Section~\ref{subsec:modeltraining} says? (2) Was stochastic depth absent from the original \popsign code and did we add it?}
% \nithin{128 -dimensional vector , 2 hand presence flag is also there . And the hands are concatenated , not separate channels. (2)we added it . }

\noindpar{\changes{MASA:}}
\changes{We keep the input keypoints, the three temporal scales and the attention pooling of each scale. We modify four parts of MASA. First, each scale's encoder is a linear embedding followed by a pre-LN transformer~\cite{xiong2020layer} with stochastic depth~\cite{huang2016deep}. A Pre-LN transformer applies layer normalization before each attention and feed-forward sublayer. Second, a learned gate fuses the three scales after pooling. Third, the classification head predicts 489 classes and is trained with MixUp~\cite{zhang2018mixup} and label smoothing~\cite{szegedy2016rethinking}. MixUp trains on convex combinations of pairs of inputs and of their corresponding labels. Label smoothing mixes each one-hot target with a uniform distribution over the classes. Fourth, a two-layer transformer encoder reconstructs the motion residuals of the masked frames and is trained jointly with the classifier as an auxiliary loss. We drop the alignment of sign features with text semantics of the original MASA~\cite{zhao2024masa}.}
% \hey{@Nithin (camera-ready) (1) Same question as in Section~\ref{subsec:modeltraining} please confirm}

\noindpar{\changes{\ac{I3D}:}}
\changes{We keep the Inception-I3D backbone and replace the 400-class Kinetics head with a newly initialized $1 \times 1 \times 1$ convolution that predicts 489 classes. Dropout of 0.5 precedes the new layer, as in the original \ac{I3D}. All parameters ($\approx$ 12.8~million), including batch normalization are fine-tuned. \ac{I3D} predicts at each temporal position, so we average logits over time to obtain one prediction per clip. We use cross-entropy with label smoothing of 0.1 in place of the per-frame binary cross-entropy in the WLASL training code.}
% \hey{@Nithin is the dropout of 0.5 in Table~\ref{tab:model_hyperparameters} applied before the new classification layer, as in the original \ac{I3D}?}\nithin{Yes, before the new classification layer }

\subsection{\changes{Data Augmentation}}\label{app:augmentation}
\changes{All augmentations are applied during training time only. Every pipeline includes left-right mirroring, because only one of the 15 signers is left-handed. Mirroring keeps the label of every \sysname sign. Two authors checked the 489-word vocabulary for pairs of signs that are mirror images of each other and found none. An ISL interpreter confirmed the check.}
% \hey{@Nithin (1) Section~\ref{subsec:mainResult} says one of the 15 is left-handed. Please confirm the count. (2) Who checked that no two signs in the 489-word vocabulary are mirror images of eahc other (an interpreter or one or more of the authors)?}\nithin{(1)Only one girl is left handed .(2) Two Authors did manually then confirmed with interpreter .}

\noindpar{\changes{\popsign:}}
\changes{The augmentations are applied in sequence, each with its own probability $p$. Temporal stretching changes the sequence length by a factor in $[0.75, 1.35]$ ($p = 0.7$). Rotation within $\pm 15^\circ$, scaling by a factor in $[0.85, 1.15]$ and a shift within $\pm 0.03$ in standardized coordinates are applied jointly ($p = 0.8$). Gaussian noise has standard deviation $0.01$ ($p=0.6$). Temporal masking replaces a contiguous block of 3 to 12 frames with Gaussian noise of standard deviation $0.05$ and clears the hand presence flags ($p = 0.4$). Mirroring swaps the two hands and negates the $x$-coordinates ($p =0.3$). A final global scaling by a factor in $[0.85, 1.15]$ follows ($p = 0.5$).}
% \hey{@Nithin please give the ranges for scaling, shifting and the Gaussian noise standard deviation, what temporal masking does (zeros whole frames? how many?), and the probability with which each augmentation is applied.}
% \nithin{Training augmentations are applied in sequence, each with its own probability: temporal stretching by a factor in [0.75, 1.35] (p = 0.7); a joint random rotation within ±15°, scaling in [0.85, 1.15], and shift within ±0.03 in standardized units (p = 0.8); Gaussian noise with $\sigma$ = 0.01 (p = 0.6); temporal masking, which replaces a contiguous block of 3 to 12 frames with low-amplitude noise ($\sigma$ = 0.05) and clears the hand-presence flags (p = 0.4); left-right mirroring, which swaps the two hands and negates x (p = 0.3); and an additional global scaling in [0.85, 1.15] (p = 0.5).}

\noindpar{\changes{MASA:}}
\changes{Random rotation within $\pm 10^\circ$, scaling, shifting, noise injection, temporal masking, and left-right mirroring. Mirroring swaps the left and right keypoint indices of the body, hands and face, and negates the $x$-coordinates.}
% \hey{@Nithin (camera-ready): (1) we wrote gaussian noise for noise injection same as Gaussian noise and assumed mirroring swaps the left/right indices of all 133 keypoints. confirm both. (2) please give ranges and probabilities as for \popsign}

\noindpar{\changes{\ac{I3D}:}}
\changes{Random horizontal flipping with probability 0.5. A random-scale crop takes a randomly placed window covering 87.5-100\% of the side of each frame's central square and resizes it to $224 \times 224$. Temporal jitter perturbs each of the 32 sampled frame positions by up to half a sampling interval. At test time, frames are sampled on the fixed grid and the full central square is resized.}

\subsection{\changes{Training Hyperparameters}}\label{app:training}
\changes{Table~\ref{tab:model_hyperparameters} lists the hyperparameters for each pipeline. All three use AdamW, a linear warm-up followed by cosine decay to a minimum learning-rate ratio of 0.05, and gradient clipping at a maximum norm of 1.0. All folds and all experiments of a pipeline use the same learning rate, weight decay, dropout, stochastic depth, MixUp and label smoothing. We evaluate the model saved after the final epoch. Each fold is a single training run with random seed 42.}

\changes{The \ac{LOSO} protocol has no validation split. We train for a fixed number of epochs and regularize \popsign and MASA with weight decay, stochastic depth~\cite{huang2016deep}, MixUp~\cite{zhang2018mixup} and label smoothing~\cite{szegedy2016rethinking}. The original \popsign baseline~\cite{popsign} trains with Adam and dropout of 0.5 and stops early on a validation set.}

\changes{The label-smoothing value of $\epsilon = 0.1$ used in all three pipelines matches the ImageNet setting used by Szegedy et al.~\cite{szegedy2016rethinking}. 
The MixUp parameter of $\alpha = 0.2$ used in \popsign and MASA matches the ImageNet setting used by Zhang et al.~\cite{zhang2018mixup}. 
The maximum stochastic-depth rate of 0.1 equals the rate of DeiT~\cite{touvron2021training}. The learning rate and weight decay of $10^{-4}$ of \ac{I3D} equal those of MASA's pre-training stage, which also uses AdamW~\cite{zhao2024masa}. MASA's 60 epochs and batch size of 64 equal those of MASA's fine-tuning stage~\cite{zhao2024masa}.}

\changes{
MASA's pre-training stage trains for 400 epochs at a learning rate of $10^{-4}$~\cite{zhao2024masa}.
Our MASA trains from scratch in a single 60-epoch stage.
For this shorter schedule, we raised the learning rate to $2 \times 10^{-4}$ and set dropout to 0.2.
The remaining values are empirically decided: learning rate, weight decay and dropout of \popsign, and the weight decay of MASA. 
% MASA's pre-training stage trains for 400 epochs at a learning rate of $10^{-4}$~\cite{zhao2024masa}. 
% Our MASA trains from scratch in a single 60-epoch stage. 
% For this shorter schedule, we raised the learning rate to $2 \times 10^{-4}$ and set dropout to 0.2. 
% The remaining values are our choices: learning rate, weight decay and dropout of \popsign, and the weight decay of MASA.
}
% \hey{@Nithin (for camera-ready): (1) you raised MASA's learning rate because it converged slowly at $10^{-4}$. which curve showed this and in which run? We need this info if a reviewer asks whether we fine-tuned on the held-out signer or something else. (2) R4 asks how we chose the values. How did you pick \popsign's lr of $10^{-4}$, weight decay of $10^{-3}$ and dropout of $0.3$ and MASA's weight decay of $5 \times 10^{-4}$? (3) Which source says the original \popsign uses Adam, dropout 0.5 and early stopping? (4) where does \ac{I3D}'s 12 epochs come from?}

\changes{The number of epochs, the warm-up and the input length differ from Table~\ref{tab:model_hyperparameters} in four cases. First, \popsign trains for 50 epochs in the vocabulary-size experiment (Section~\ref{subsec:vocabSize}). Its Top-1 accuracy on the training videos stopped rising before epoch 50 in a pilot of about 100 epochs. The reported vocabulary-size results come from the new 50-epoch runs. Second, MASA trains for 100 epochs in the training-signer experiment (Section~\ref{subsec:numberofsigners}) to match \popsign. Third, MASA warms up for 2 epochs in the training-data (Section~\ref{subsec:trainingData}) and vocabulary-size experiments. Fourth, in the frame-rate experiment (Section~\ref{subsec:framerate}), the three temporal scales of MASA take 30, 15 and 7 frames.}

\noindpar{\changes{\popsign:}}
\changes{Trained from scratch using cross-entropy loss and MixUp ($\alpha = 0.2$), stochastic depth rises linearly to 0.1 in the last encoder layer (Appendix~\ref{subsec:archMod}).}
% \hey{@Nithin is drop path of 0.1 the same stochastic depth described in Appendix~\ref{subsec:archMod} (rising linearly to 0.1 in the last layer), or a separate setting?}\nithin{It is same setting only}

\noindpar{\changes{MASA}:}
\changes{Trained from scratch using cross-entropy loss plus the motion-residual reconstruction loss on the masked frames, weighted by $\lambda = 0.1$. The decoder input masks 40\% of the frames. Training uses MixUp ($\alpha = 0.2$), the stochastic depth rising linearly to 0.1, and automatic mixed precision.}
% \hey{@Nithin (camera-ready) (1) Does MASA's stochastic depth rise linearly with depth to 0.1 as done for \popsign?}

\noindpar{\changes{\ac{I3D}:}}
\changes{Fine-tuned from pretrained weights with automatic mixed precision on the 64-frame subsampled videos of Appendix~\ref{app.featureRep}.}

% % Required package
% \usepackage{booktabs}

\begin{table*}[t]
\centering
\caption{Training hyperparameters of \popsign, MASA, and \ac{I3D}.}
\label{tab:model_hyperparameters}
\small
\setlength{\tabcolsep}{12pt}
\renewcommand{\arraystretch}{1.12}

\begin{tabular}{lccc}
\toprule
\textbf{Hyperparameter} &
\textbf{\popsign} &
\textbf{MASA} &
\textbf{\ac{I3D}} \\
\midrule

Input frames          & 150 & 150 & 32 \\
Batch size              & 32  & 64  & 16 \\
Training epochs         & 100 & 60  & 12 \\
Optimizer               & AdamW & AdamW & AdamW \\
Learning rate           & $1\times10^{-4}$ &
                          $2\times10^{-4}$ &
                          $1\times10^{-4}$ \\
Weight decay            & $1\times10^{-3}$ &
                          $5\times10^{-4}$ &
                          $1\times10^{-4}$ \\
Learning rate scheduler & \multicolumn{3}{c}
                          {Linear warmup + cosine decay} \\
Warmup epochs           & 5 & 3 & 2 \\
Minimum LR ratio        & 0.05 & 0.05 & 0.05 \\
\midrule

Model dimension         & 256 & 256 & I3D architecture \\
Attention heads         & 8 & 8 & -- \\
Transformer layers      & 4 & 4 & -- \\
Feed-forward dimension  & 512 & 512 & -- \\
Dropout                 & 0.3 & 0.2 & 0.5 \\
Label smoothing         & 0.1 & 0.1 & 0.1 \\
MixUp ($\alpha$)          & 0.2 & 0.2 & -- \\
Gradient clipping
(maximum norm)   & 1.0 & 1.0 & 1.0 \\
Random seed             & 42 & 42 & 42 \\

\bottomrule
\end{tabular}
\end{table*}

\end{document}